\documentclass[sigconf]{acmart}
\AtBeginDocument{%
  }

\setcopyright{acmlicensed}
\copyrightyear{2018}
\acmYear{2018}
\acmDOI{XXXXXXX.XXXXXXX}
\acmConference[KDD 27]{KDD 27: ACM SIGKDD Conference on Knowledge Discovery and Data Mining}{August 09, 2027}{San Jose, California, USA}
\acmISBN{978-1-4503-XXXX-X/2018/06}

\author{Bingqing Liu}
\affiliation{%
  \institution{School of Artificial Intelligence and Automation, Huazhong University of Science and Technology}
  \city{Wuhan}
  \country{China}
}
\email{liubingqing24@hust.edu.cn}

\author{Wei Liu}
\authornote{Corresponding authors. This paper has been accepted by KDD 2027.}
\affiliation{%
  \institution{National University of Singapore}
  \city{Singapore}
  \country{Singapore}
}
\email{weiliu87@nus.edu.sg}

\author{Yuhua Li}
\affiliation{%
  \institution{School of Computer Science and Technology, Huazhong University of Science and Technology}
  \city{Wuhan}
  \country{China}
}
\email{idc_liyuhua@hust.edu.cn}

\usepackage{hyperref}
\usepackage{url}

\usepackage{amsmath,amsthm}

\usepackage{booktabs}
\usepackage{geometry}
\usepackage{booktabs}
\usepackage{multirow}
\usepackage{adjustbox}
\usepackage{caption}
\usepackage{subcaption}
\usepackage{makecell}
\usepackage{graphicx}
\usepackage{latexsym}
\usepackage{enumitem}
\usepackage[T1]{fontenc}
\usepackage[table]{xcolor}
\usepackage{bm} % 导言区加载

\newcommand{\best}[1]{\bm{#1}}

\newcommand{\second}[1]{\underline{#1}}
\usepackage[utf8]{inputenc}
\usepackage{microtype}
\begin{document}

%% allowing the author to define a "short title" to be used in page header s.
\title{Locating and Editing Factual Associations in Graph Transformers}

\begin{abstract}
Graph Transformers have achieved state-of-the-art performance in complex graph learning, yet the factual knowledge encoded within their parameters remains static post-training. Updating this knowledge to correct errors or incorporate new data is essential, but conventional solutions—full retraining and naive fine-tuning—are either computationally prohibitive or prone to severe catastrophic forgetting. Although knowledge editing has enabled surgical, low-cost updates in large language models, its adaptation to graph-structured data remains unexplored due to the non-Euclidean topology and complex relational dependencies inherent to graphs. In this work, we bridge this gap by introducing the first knowledge editing framework tailored for Graph Transformers. We begin with a causal mediation analysis that identifies the specific modules and layers causally responsible for retrieving factual associations. Guided by these mechanistic insights, we restrict parameter updates to localized components and formulate a targeted editing objective based on key-value remapping, which simultaneously injects new knowledge and preserves unrelated facts. We evaluate our method on eight benchmark datasets spanning three graph learning tasks: graph classification, node classification, and link prediction. The experiments systematically cover three practical scenarios: single-fact editing, multi-fact batch editing, and multi-fact sequential editing. Across all settings, our approach consistently and significantly outperforms existing adaptation strategies for knowledge updates, achieving high editing accuracy while incurring substantially lower forgetting rates on pre-trained knowledge. Code is available at \url{https://github.com/lbq8942/GraphKE}.

\end{abstract}





\maketitle

\begin{figure*}[t]
  \centering
  \includegraphics[width=0.95\linewidth]{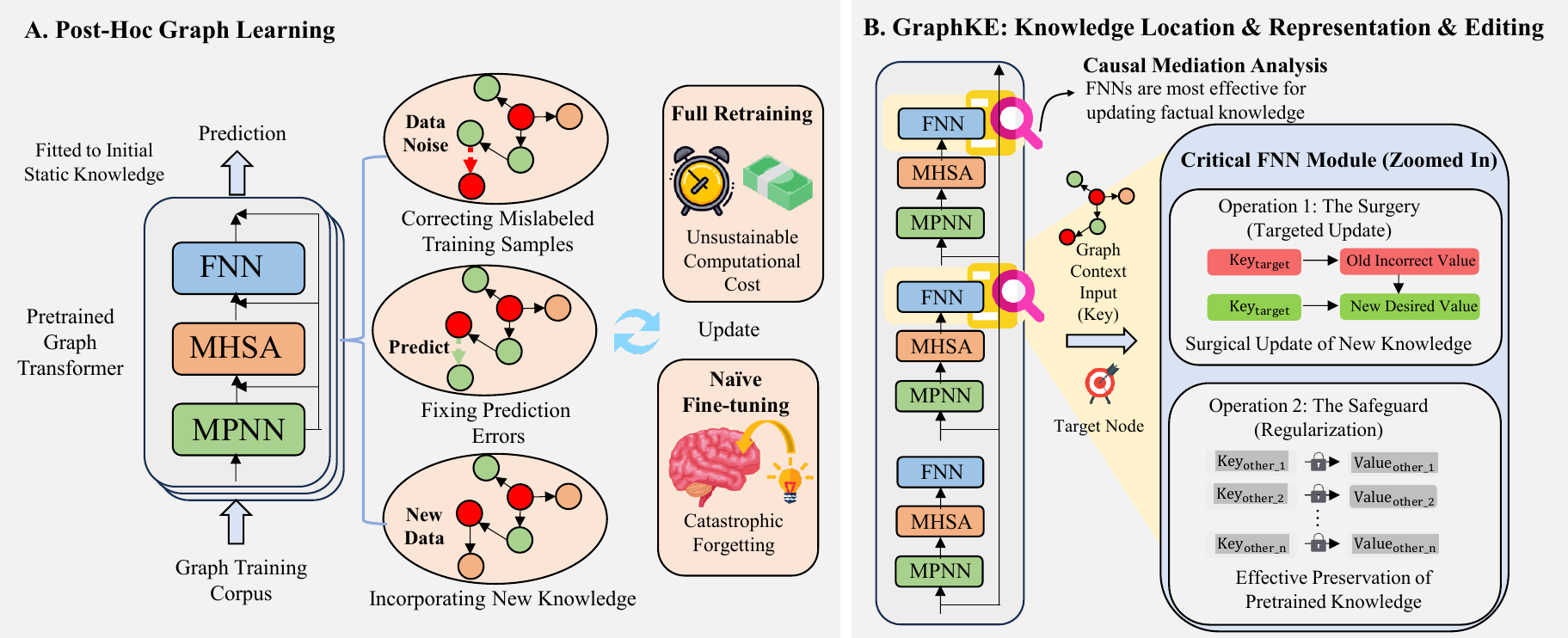}
\caption{Post-hoc Graph Learning and Knowledge Editing Pipeline. (A) Scenarios necessitating post-hoc knowledge updates: (i) correcting mislabeled training samples, (ii) rectifying misclassified instances, and (iii) incorporating emerging new data. (B) Our proposed GraphKE framework: causal mediation analysis localizes factual knowledge to specific modules and layers, followed by targeted key-value knowledge representation learning and remapping that surgically injects new knowledge while effectively preserving unrelated factual associations.}
  \label{fig:intro}
\end{figure*}
\section{Introduction}
\label{sec:introduction}
Graph Transformers have recently emerged as a powerful paradigm for graph representation learning, achieving state-of-the-art performance across a wide spectrum of tasks, from molecular property prediction to social network analysis and recommendation systems \citep{rampavsek2022recipe,wang2022powerful,bo2023survey,kreuzer2021rethinking}. Despite these  advances, a critical and often overlooked challenge persists: the knowledge encoded in their parameters may be erroneous even after extensive training, and can become outdated over time. For example, certain training samples may still be mispredicted, or the model may encounter new training samples after training. Such scenarios call for an effective mechanism to update target knowledge without forgetting previously acquired knowledge (see Figure~\ref{fig:intro}). The conventional remedy to this problem is either full retraining from scratch or naive fine-tuning on the updated data. Unfortunately, both strategies present prohibitive drawbacks. Full retraining incurs unsustainable computational costs, particularly as model and dataset scales grow, while naive fine-tuning is notoriously susceptible to catastrophic forgetting—a phenomenon in which the model rapidly overwrites its previously acquired knowledge upon exposure to new knowledge \citep{luo2025empirical,wang2024comprehensive,kirkpatrick2017overcoming,liang2026gated}. Consequently, effectively updating target knowledge while preserving previously acquired knowledge remains a fundamental challenge for Graph Transformers in real-world applications.

In parallel, the natural language processing (NLP) community has made significant strides in addressing a similar challenge through knowledge editing—a suite of lightweight techniques that enable surgical, post-hoc modifications to a model's factual associations without full retraining \citep{meng2022locating,mitchellfast}. By localizing the storage of factual knowledge to specific parameters and intervening at those points, these methods have shown remarkable promise in updating large language models (LLMs) efficiently and with minimal collateral damage. Yet, the direct transfer of such techniques to the graph domain is far from straightforward. This difficulty stems from two fundamental discrepancies between graphs and text. First, knowledge editing in NLP typically operates on subject-relation-object triples, where updates are anchored to a well-defined subject \citep{fangalphaedit,gupta2024unified,mengmass}; in contrast, factual knowledge in graphs lacks such explicit subject grounding and is instead distributed across entangled structural and semantic contexts. Second, unlike the regular, sequential topology of language, graphs reside in a non-Euclidean space with irregular connectivity and heterogeneous node degrees. Together, these discrepancies make both the localization and modification of knowledge in graphs fundamentally more challenging than in text.

In this work, we take the first step toward bridging this critical gap by introducing \textbf{GraphKE}, a principled \textbf{K}nowledge \textbf{E}diting framework specifically designed for Graph Transformers. To identify where interventions are most effective, we first conduct a causal mediation analysis across different layers and module types—including message passing neural networks (MPNN), multi-head self-attention networks (ATTN), and feed-forward networks (FNN)—by systematically ablating their intermediate representations and measuring the resultant impact on final predictions. Our analysis yields three key insights. First, a node's degree is not a reliable indicator of its causal influence. Second, the causally critical layers of the ATTN, FNN, and MPNN modules can appear in early, middle, or late positions, varying with datasets and labels. Third, among all modules, the FNN exhibits the highest discriminability across labels, making it the most suitable target for parameter updates, with minimal interference with unrelated samples. Within each causally critical FNN  layer,  we represent the factual knowledge to be inserted as a set of new key-value pairs, where the key encodes the structural and semantic context of the input (e.g., a target node or subgraph), and the value captures the desired new knowledge. Concurrently, we retain the original key-value pairs associated with the pre-existing facts that must be safeguarded. The editing operation then performs a constrained optimization that remaps the key-value associations, precisely injecting the new factual knowledge while minimizing interference with unrelated factual associations.

We evaluate GraphKE on eight benchmark datasets spanning three graph learning tasks: graph classification, node classification, and link prediction. The experiments systematically cover three practical scenarios: single-fact editing, multi-fact batch editing, and multi-fact sequential editing. Under the single-fact editing setting, GraphKE retains 98\% of the original knowledge, whereas baseline models lose nearly half. This performance gap expands substantially when multiple edits are applied sequentially: prior approaches suffer from progressive overwriting, erasing both pre-existing and recently added facts, while GraphKE sustains its accuracy across the entire sequence. Furthermore, we extend our evaluation to graph foundation models (GFMs) by injecting task-specific knowledge. The edited GFMs exhibit enhanced performance on target tasks while preserving robust zero-shot generalization capabilities on unrelated domains.

We organize the paper as follows. \S\ref{sec:related_work} reviews related work. \S\ref{sec:loc} localizes factual knowledge in Graph Transformers. \S\ref{sec:edit} details the knowledge representation and our editing mechanism. \S\ref{sec:exp} presents experimental results, and \S\ref{sec:conclusion} concludes with limitations.
\section{Related Work}
\label{sec:related_work}

\begin{figure}[t]
    \centering
    \includegraphics[width=1\linewidth]{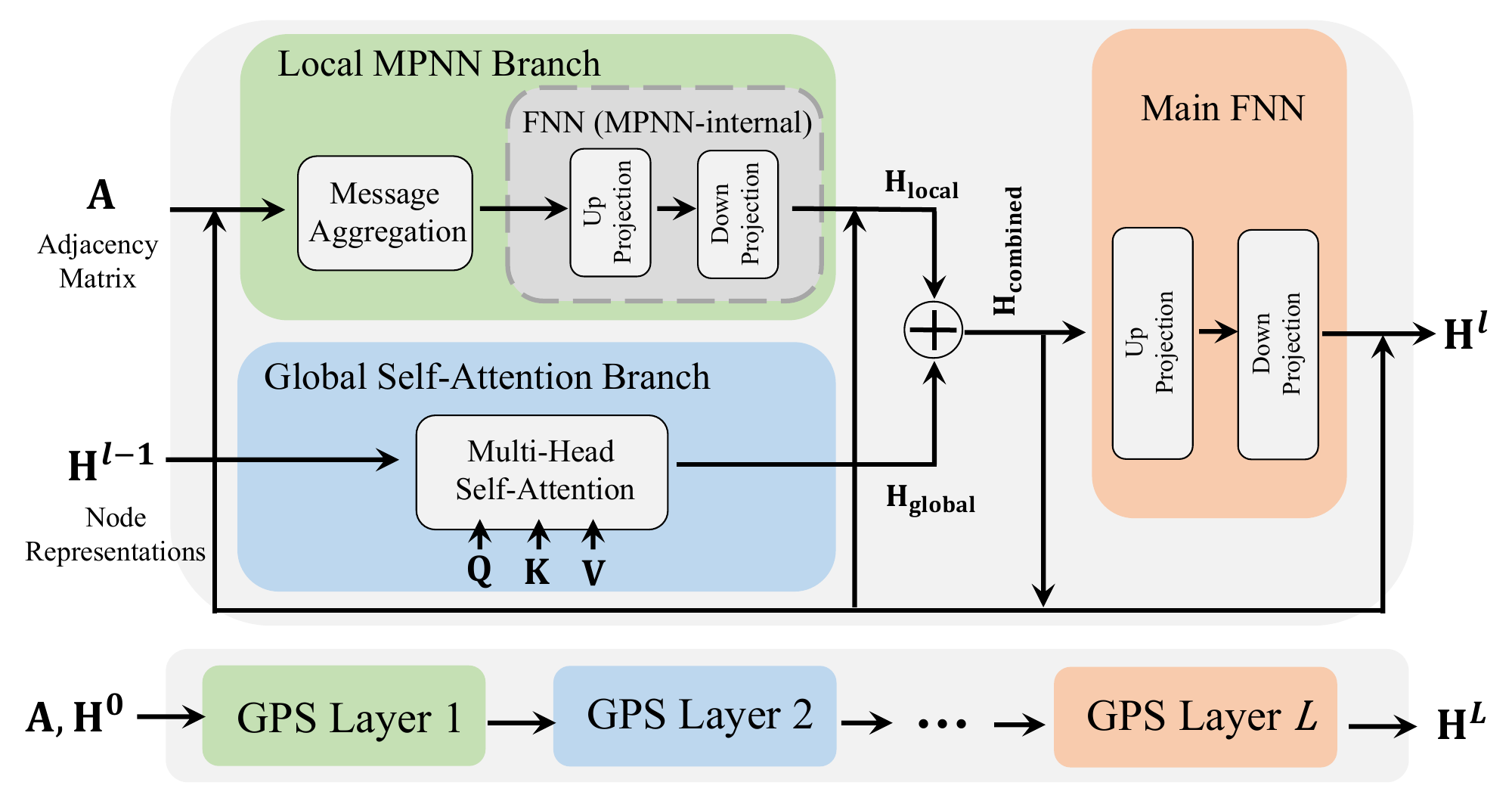}
    \caption{Overview of the GPS Graph Transformer architecture.}
        % \caption{Overview of the GPS architecture. Each layer comprises parallel local MPNN and global attention branches, whose outputs are fused and processed through an FNN module. Multiple such layers are stacked to progressively refine node representations.}
    \label{fig:gps}
\end{figure}
\subsection{Graph Transformers}
\label{subsec:gt}
Graph Transformers (GTs) overcome the limitations of traditional GNNs in capturing long-range dependencies by adapting self-attention to graph data \citep{shehzad2026graph}. Since graphs lack intrinsic order, GTs rely on positional encodings (PEs) such as Laplacian eigenvectors \citep{rampavsek2022recipe,kreuzer2021rethinking}, random walks \citep{dwivedi2022graph}, or shortest-path distances \citep{ying2021transformers} to inject structural bias. Representative models include Graphormer \citep{ying2021transformers}, SAN \citep{kreuzer2021rethinking}, GPS \citep{rampavsek2022recipe}, and Polynormer \citep{deng2024polynormer}. To address the quadratic complexity of global attention on large-scale graphs, recent works employ hierarchical clustering \citep{zhang2022hierarchical,zhu2023scalable}, sparse attention \citep{rampavsek2022recipe,shirzad2023exphormer,kong2023goat}, or neighborhood sampling \citep{zhao2021gophormer,chen2023nagphormer,dwivedi2023graph} to improve scalability without sacrificing performance.

For post-hoc graph learning, existing methods mainly draw from continual learning; we refer readers to surveys \citep{wang2024comprehensive,yuan2026continual}. Representative approaches include ER-GNN \citep{liu2021overcoming}, DMSG \citep{Qiao2024TowardsCR}, and LTF \citep{liu2025selective} for representative node replay \citep{Liu2023PUMAEC,liu2023cat,mondal2024stochastic}; TWP \citep{zhou2021overcoming} for topology-aware parameter regularization; and SSRM \citep{su2023towards} for mitigating structural distribution shifts. Another common scenario in graph continual learning is dynamic graph learning \citep{zheng2025surveydynamic,kazemi2020representation}, which aims to encode temporal structural evolutions (e.g., node/edge additions and deletions) into low-dimensional representations and typically requires storing the entire graph history to capture long-term dependencies.

\subsection{Knowledge Editing}
Knowledge editing (KE) has emerged as a critical paradigm for enabling efficient post-hoc knowledge updates to pretrained models without full retraining~\citep{maperturbation,gu2024model}. Existing methods primarily fall into two categories: meta-learning-based editors and the locate-then-edit (LTE) family. Meta-learning approaches train hypernetworks to predict efficient parameter updates, with representative works including MEND~\citep{mitchellfast}, MALMEN~\citep{tan2024massive}, and RLEdit~\citep{li2025reinforced}. In contrast, LTE methods directly modify critical internal weights. For instance, ROME~\citep{meng2022locating} applies rank-one updates to a specific MLP layer to modify a single factual association, while MEMIT~\citep{mengmass} extends this paradigm to massive batch editing across multiple layers. Furthermore, AlphaEdit~\citep{fangalphaedit} and BetaEdit~\citep{liu2026betaedit} advance these methods to sequential editing settings, simultaneously safeguarding both previously edited knowledge and pretrained knowledge~\citep{liu2025edit}. While KE has been extensively studied in natural language processing and large language models~\citep{wang2024knowledge,shidualedit,liu2026editing,liu2026rethinking}, its adaptation to the graph domain remains unexplored. Our work bridges this gap by extending the KE paradigm to graph-structured data.

\section{Knowledge Location in Graph Transformers}
\label{sec:loc}
\begin{figure*}[htbp]
    \centering
    \includegraphics[width=0.95\textwidth]{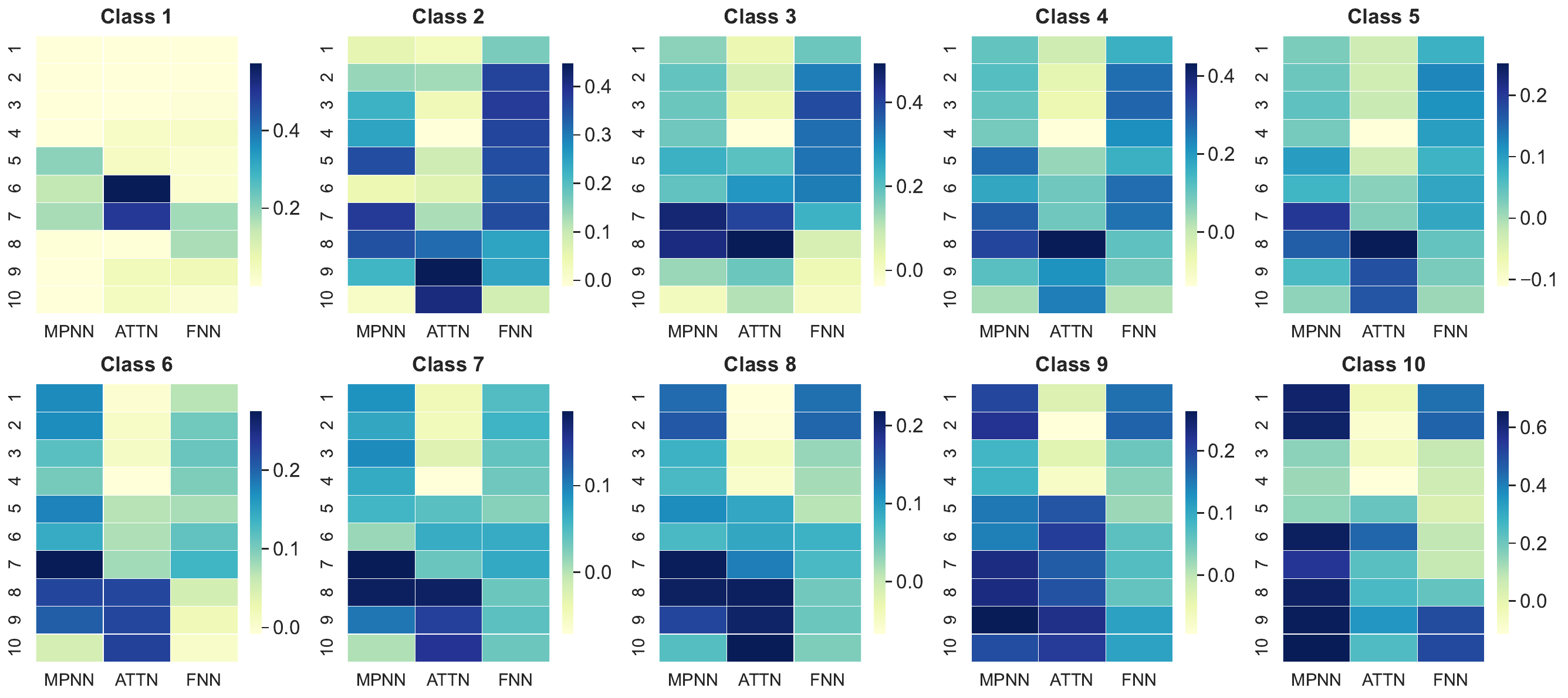}
    \caption{Recovery Effect heatmap across 10 GPS layers and three modules (MPNN, ATTN and FNN) for different classes. Darker colors indicate a stronger causal contribution to restoring correct predictions.}
    \label{fig:layer_module_heatmap}
\end{figure*}
\begin{figure}[t!]
    \centering
    \includegraphics[width=0.45\textwidth]{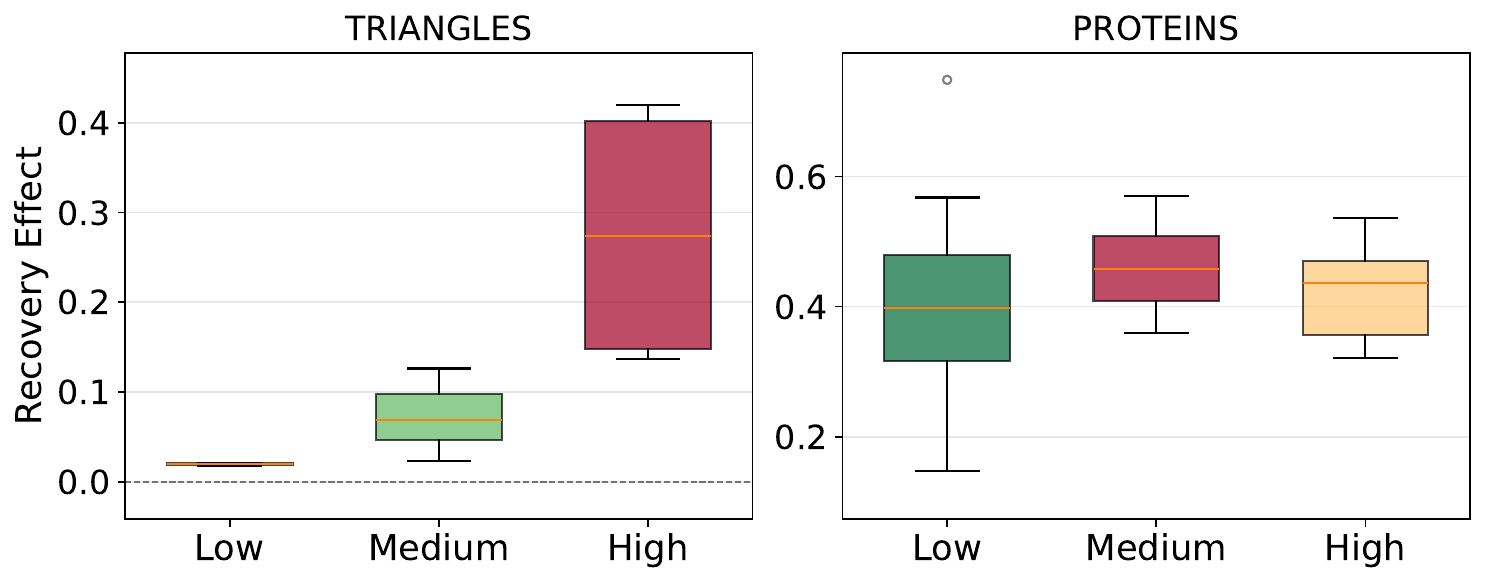}
    \caption{Recovery Effect of individual nodes grouped by degree (low, medium, high) across datasets.}
    \label{fig:node_contribution}
\end{figure}
As discussed in Section \ref{subsec:gt}, numerous Graph Transformer (GT) architectures have been proposed. In this work, we adopt GPS \citep{rampavsek2022recipe} as our backbone for two primary reasons: (1) it is a state-of-the-art general framework that unifies diverse GT variants, and (2) it serves as the standard GT implementation in PyTorch Geometric\footnote{\url{https://github.com/pyg-team/pytorch_geometric}}, which facilitates reproducibility.

\subsection{GPS Graph Transformer}

The GPS Graph Transformer is composed of $L$ stacked layers, each designed to simultaneously capture local structural information and long-range dependencies. Within each layer, two parallel branches operate on the input node representations: a local Message Passing Neural Network (MPNN) that aggregates neighborhood information based on graph topology, and a global Multi-Head Self-Attention network (ATTN) that models pairwise interactions across all nodes. The outputs from these two branches are combined via element-wise addition, followed by a two-layer Feed-Forward Network (FNN). A residual connection is applied to preserve gradient flow and stabilize training. Formally, the update rule for the $l$-th layer ($1 \leq l \leq L$) is defined as:
\begin{equation}
\begin{aligned}
    \mathbf{H}_{\text{local}}^{(l)} &= \text{MPNN}(\mathbf{H}^{(l-1)}, \mathbf{A}), \\
    \mathbf{H}_{\text{global}}^{(l)} &= \text{ATTN}(\mathbf{H}^{(l-1)}, \mathbf{H}^{(l-1)}, \mathbf{H}^{(l-1)}), \\
    \mathbf{H}_{\text{combined}}^{(l)} &= \mathbf{H}_{\text{local}}^{(l)} + \mathbf{H}_{\text{global}}^{(l)}, \\
    \mathbf{H}^{(l)} &= \mathbf{H}^{(l-1)} + \text{FNN}(\mathbf{H}_{\text{combined}}^{(l)}),
\end{aligned}
\label{eq:gps_layer}
\end{equation}
where $\mathbf{H}^{(l)}$ denotes the node representations at layer $l$, $\mathbf{H}^{(0)}$ is the initial node feature, and $\mathbf{A}$ is the adjacency matrix. By stacking $L$ such layers, the model progressively refines node representations. The final node representations are obtained as:
\begin{equation}
    \mathbf{H}^{(L)} = \text{GPS}_L\left( \cdots \text{GPS}_1(\mathbf{H}^{(0)}, \mathbf{A}) \cdots \right).
\label{eq:gps_stack}
\end{equation}
The overall architecture is illustrated in Figure~\ref{fig:gps}.

\subsection{Causal Mediation Analysis}
\label{subsec:cma}
To enable precise knowledge updates in pretrained Graph Transformers (GTs), it is essential to identify which specific modules, layers, and nodes are primarily responsible for encoding knowledge. By localizing these critical components, we can restrict updates to them while leaving the rest intact, thereby better preserving unrelated knowledge. We employ Causal Mediation Analysis (CMA)~\citep{meng2022locating} to locate these components.

Without loss of generality, we conduct our analysis on a 10-layer Graph Transformer pretrained on TRIANGLES, a 10-class graph classification benchmark, with training details, dataset descriptions, architectural hyperparameters, and additional CMA experiments deferred to Appendix~\ref{app:add_exp}. Given a pretrained GT, we select samples on which the model makes correct predictions, indicating that the relevant knowledge for these graphs has been successfully encoded in the model's parameters.

For each selected sample, we conduct two types of baseline forward passes:
\begin{enumerate}
    \item \textbf{Clean Run}: A standard forward pass with the original input $\mathbf{H}^{(0)}$, yielding the correct prediction $\hat{\mathbf{y}}_{\text{clean}}$.
    \item \textbf{Corrupted Run}: A forward pass where $\mathbf{H}^{(0)}$ is perturbed by Gaussian noise, resulting in degraded predictions $\hat{\mathbf{y}}_{\text{corrupt}}$.
\end{enumerate}
Building upon these two baselines, we introduce an intervention-based \textbf{Recovery Run} to probe the causal contributions of individual modules, layers, and nodes. The specific intervention strategies differ across analysis granularities and are detailed in what follows.

\subsubsection{Causal Analysis on Modules and Layers}
To isolate the contribution of specific modules and layers, we perform the Recovery Run as follows: for a target module (MPNN, ATTN, or FFN) at layer $l$, we intervene during the corrupted forward pass by restoring the target module's output to its clean-run value while keeping all other components in their corrupted states. The model then continues forward propagation with this restored representation. The resulting prediction probability, denoted as $\hat{\mathbf{y}}_{\text{interv}}$, reflects the extent to which restoring the target module  at layer $l$ can recover the model's correct behavior. We quantify the \textbf{Recovery Effect} of module $m$ at layer $l$ as:
\begin{equation}
    \text{RE}(m, l) = \frac{\hat{\mathbf{y}}_{\text{interv}} - \hat{\mathbf{y}}_{\text{corrupt}}}{\hat{\mathbf{y}}_{\text{clean}}-\hat{\mathbf{y}}_{\text{corrupt}}},
\end{equation}
Computing this metric across all classes yields a $10 \times 10 \times 3$ tensor (10 classes $\times$ 10 layers $\times$ 3 modules). Figure~\ref{fig:layer_module_heatmap} visualizes the Recovery Effects averaged across samples within each class, with variance provided in Appendix~\ref{app:cma}. 

\textbf{Key Findings.} Our causal tracing reveals three principal insights into knowledge patterns in Graph Transformers:
(1) MPNN, ATTN, and FFN are all critical for predictive recovery;
(2) Causal patterns in GTs are strongly class-dependent: inter-class recovery effects can vary significantly, whereas intra-class effects exhibit low variance, indicating similar knowledge patterns within each category;
(3) GTs exhibit heterogeneous patterns: recovery effects can vary across datasets and classes rather than following uniform pathways, and critical layers for ATTN, MPNN and FFN are distributed flexibly across early, middle, or late stages. This contrasts sharply with findings in LLMs ~\citep{meng2022locating}, where FFN and ATTN exert causal influence predominantly in early and late layers, respectively.

\subsubsection{Causal Analysis on Nodes}
In LLMs, intervening on subject tokens typically yields high Recovery Effects \citep{meng2022locating}. In graph-structured data, however, there is no such explicit ``subject'' concept. We instead treat high-degree nodes as their functional counterpart, as they emerge as topological hubs connecting to most neighborhoods. This motivates a fundamental question: \textit{Are high-degree nodes more causally important than low-degree ones?} 

To address this, we investigate the causal contributions of individual nodes. Specifically, during the corrupted forward pass, we intervene by restoring the representations of a target node $i$ to their clean-run values at every layer $l$ and across all three modules, while keeping all other nodes corrupted. The model then continues propagation, producing the intervened prediction $\hat{\mathbf{y}}_{\text{interv}}(i)$. This procedure measures the extent to which a single node can recover the model's correct behavior. We quantify the Recovery Effect of node $i$ as:
\begin{equation}
    \text{RE}(i) = \frac{\hat{\mathbf{y}}_{\text{interv}}(i) - \hat{\mathbf{y}}_{\text{corrupt}}}{\hat{\mathbf{y}}_{\text{clean}} - \hat{\mathbf{y}}_{\text{corrupt}}}.
\end{equation}
Figure~\ref{fig:node_contribution} presents the results. For each sample, nodes are partitioned into three groups based on degree (low, medium, and high). The Recovery Effects are first averaged within each group per sample and then averaged across all samples to obtain the final causal contribution for each degree group.

\textbf{Key Findings.}  Node-level causal contributions exhibit dataset-dependent patterns rather than following a universal degree-based rule: on TRIANGLES (left), high-degree nodes exhibit substantially higher Recovery Effects than lower-degree nodes; on PROTEINS (right), however, this advantage disappears, indicating that a node's degree is not a reliable indicator of its causal contribution.

% \medskip
\subsubsection{From Causal Analysis to Intervention Strategy.}

The preceding causal analysis motivates us to target components that exert the greatest causal influence on predictions for knowledge editing. We propose to intervene specifically on the FFN module, as it exhibits the most distinct cross-class causal patterns: the critical FFN layers differ across classes—some rely on early layers, others on late. This high class-wise discriminability ensures that updating knowledge for one class minimally interferes with others. To quantify this property, we compute the average pairwise Pearson correlation of per-class layer-wise causal contribution vectors, where lower correlation indicates higher discriminability; Table~\ref{tab:module_discriminability} summarizes the results. Across the four datasets, the FFN module consistently achieves the highest discriminability, whereas ATTN exhibits the lowest discriminability, as its contribution patterns are largely class-invariant (e.g., late layers for TRIANGLES). The MPNN module also exhibits good discriminability, which we attribute to its internal FNN sub-module—removing it significantly reduces discriminability (see Appendix \ref{app:cma}). Given that degree-based rules fail to reliably identify causally critical nodes, we intervene on all nodes rather than restricting edits to high-degree ones, ensuring that our updates capture the full structural context.

\begin{table}[t!]
\centering
\caption{Average pairwise Pearson correlation of per-class layer-wise causal contribution profiles across modules.}
\label{tab:module_discriminability}
\begin{tabular}{cccc}
\toprule
Dataset& MPNN & ATTN & FFN\\
\midrule
TRIANGLE & 0.51 & 0.67 & 0.21\\
PROTEINS & 0.42 & 0.54 & 0.42\\
COIL & 0.39 & 0.77 & 0.32\\
ENZYMES & 0.46 & 0.63 & 0.34\\
\bottomrule
\end{tabular}
\end{table}

Note that our intervention strategy is derived from causal tracing on the model's pretrained knowledge base (Figures~\ref{fig:layer_module_heatmap}, \ref{fig:node_contribution} and Table~\ref{tab:module_discriminability}), not on the knowledge to be updated. This is because the new knowledge has not yet been incorporated into the model parameters at the time of knowledge updating, and thus identifying its causal critical components is infeasible.

\section{Knowledge Editing in Graph Transformers}
\label{sec:edit}
\subsection{Problem Formulation}

Following our causal analysis in Section~\ref{subsec:cma}, we adopt the graph classification setting for knowledge editing, without loss of generality to other tasks such as node classification or link prediction, as detailed in
Appendix~\ref{app:node_link_editing}. A knowledge item is formalized as a pair \((\mathcal{G}, y)\), where \(\mathcal{G}\) is an input graph and \(y\) its corresponding class label. A knowledge edit is then defined as a triplet
\[
(\mathcal{G}, y_{\text{old}}, y_{\text{new}}),
\]
where \(y_{\text{old}} = f(\mathcal{G})\) is the model's original prediction and \(y_{\text{new}}\) is the intended target. The objective is to modify the original model \(f\) to an updated model \(f'\) such that \(f'(\mathcal{G}) = y_{\text{new}}\).

However, correct prediction on the edited sample alone is insufficient. We further require that the updated model preserves its behavior on unrelated inputs. That is, for any graph \(\mathcal{G}_p \neq \mathcal{G}\) drawn from the pretraining distribution, the model's predictions remain unchanged: \(f'(\mathcal{G}_p) = f(\mathcal{G}_p)\). This requirement, commonly referred to as \textbf{locality}, ensures that the editing operation is surgically precise: it modifies only the targeted knowledge while leaving all other pretrained knowledge intact.

\subsection{Knowledge Editing}
\label{subsec:ke}
Guided by the intervention strategy (Section~\ref{subsec:cma}), we target causally critical FFN layers for knowledge editing. The FFN consists of two linear transformations: an up-projection and a down-projection. The up-projection matrix is commonly referred to as the key matrix, while the down-projection, parameterized by a weight matrix \(W\), functions as a value memory that directly governs the FFN output. Following established practices in LLM knowledge editing \citep{meng2022locating,mengmass,fangalphaedit}, we apply our edits on the down-projection layer.

Let \(k \in \mathbb{R}^{d_{\text{in}}}\) denote the input to \(W\), and \(v \in \mathbb{R}^{d_{\text{out}}}\) denote the corresponding output, such that \(v = W k\). Together, \((k, v)\) form a key-value pair that encodes a specific piece of knowledge. The core idea of knowledge editing is to identify a modified value \(v' \in \mathbb{R}^{d_{\text{out}}}\) such that replacing \(v\) with \(v'\) during the forward pass changes the model's prediction from \(y_{\text{old}}\) to \(y_{\text{new}}\) — analogous to the Recovery Run in Section~\ref{subsec:cma}. That is, \((k, v)\) encodes the old knowledge \((\mathcal{G}, y_{\text{old}})\), while \((k, v')\) encodes the new knowledge \((\mathcal{G}, y_{\text{new}})\). Recall that our intervention strategy in Section~\ref{subsec:cma} suggests intervening on all nodes rather than on a single node or a subset thereof. To obtain such \(v'\) for each node, we adopt a gradient-based optimization approach, formulating the intervention as per-node additive updates:
\[
v_i' \rightarrow v_i + \delta_i, \quad i = 1, \dots, I,
\]
where \(I\) is the number of nodes in \(\mathcal{G}\), and \(\delta_i \in \mathbb{R}^{d_{\text{out}}}\) is a learnable residual vector specific to node \(i\), initialized as \(\mathbf{0}\). All \(\{\delta_i\}_{i=1}^I\) are jointly optimized by minimizing the cross-entropy loss between the model's prediction and the target label \(y_{\text{new}}\):
\begin{equation}
\mathcal{L}(\{\delta_i\}_{i=1}^I) = \text{CrossEntropy}\Bigl(f_{\{v_i \rightarrow v_i + \delta_i\}}(\mathcal{G}),\; y_{\text{new}}\Bigr).
\label{eq:node_loss}
\end{equation}
During optimization, only residual vectors \(\{\delta_i\}_{i=1}^I\) are updated; all other model parameters remain frozen. After optimization, the key-value pairs \(\{k_i, v_i'\}_{i=1}^I\) collectively represent the new knowledge to be inserted, which we compactly denote as \((K, V')\).

Given these target pairs, the goal is to find a weight update \(\Delta \in \mathbb{R}^{d_{\text{out}} \times d_{\text{in}}}\) such that the updated matrix \(W' = W + \Delta\) satisfies \(W' K = V'\), ensuring \(f'(\mathcal{G}) = y_{\text{new}}\). However, modifying \(W\) risks disrupting unrelated pretrained knowledge, i.e., \(f'(\mathcal{G}_p) \neq f(\mathcal{G}_p)\) for \(\mathcal{G}_p \neq \mathcal{G}\). To preserve locality, a preservation set \((K_p, V_p)\) is extracted from the pretrained model on input \(\mathcal{G}_p\), and the update is constrained to enforce \(W' K_p = V_p\), thus ensuring \(f'(\mathcal{G}_p) = f(\mathcal{G}_p)\). Next, we detail how to derive this weight update in two distinct settings: \textbf{batch editing} and \textbf{sequential editing}.

\subsubsection{Batch Editing}
Batch editing addresses the scenario where a set of new knowledge items \(\mathcal{D}_{\text{edit}} = \{(\mathcal{G}_1, y_1), \dots, (\mathcal{G}_M, y_M)\}\) arrives simultaneously and must be incorporated in a single update. Let \((K_i, V'_i)\) denote the target key-value pairs for each item; these are concatenated into aggregate matrices \(K_e = [K_1, \dots, K_M]\) and \(V'_e = [V'_1, \dots, V'_M]\). Without loss of generality, we formulate the following objective to solve for the optimal update \(\Delta\) \citep{mengmass}:\footnote{We can also use editing objectives proposed in \citep{gupta2024unified,fangalphaedit,liu2026betaedit,liu2026editing,liu2026rethinking}.}
\begin{equation}
    \mathcal{L}(\Delta) = 
    \underbrace{\| (W + \Delta) K_e - V'_e \|_F^2}_{\text{edit efficacy}} 
    + \lambda 
    \underbrace{\| (W + \Delta) K_p - V_p \|_F^2}_{\text{edit locality}},
    \label{eq:batch_obj}
\end{equation}
where \(\lambda > 0\) balances knowledge injection against preservation. Since \(W K_p = V_p\), the regularization term simplifies to \(\| \Delta K_p \|_F^2\). This convex quadratic problem admits a closed-form solution. Setting the gradient with respect to \(\Delta\) to zero yields \citep{mengmass}:
\begin{equation}
    \Delta = R_e K_e^\top \left( K_e K_e^\top + \lambda K_p K_p^\top \right)^{-1},
    \label{eq:batch_solution}
\end{equation}
where \(R_e = V'_e - W K_e\) is the residual error of the pretrained model on the target key-value pair $(K_e,V_e')$.

% This closed-form solution offers several practical advantages. First, only the matrix \(C_0 \in \mathbb{R}^{d_{\text{in}} \times d_{\text{in}}}\) needs to be stored for future edits; its size is fixed and does not scale with the number of protected samples \(n_0\). Second, when \(n_0\) is large, \(K_0\) can be decomposed into smaller chunks \(K_0 = [K_{0,1}; K_{0,2}; \ldots]\), and \(C_0\) can be computed incrementally as the sum of per-chunk contributions, enabling efficient memory management.

\subsubsection{Sequential Editing}

Sequential editing addresses the scenario where new knowledge arrives incrementally and the model must adapt immediately. Suppose we have already performed \(t-1\) edits, yielding the updated weight matrix $W_{t-1} = W_0 + \sum_{m=1}^{t-1} \Delta_m$,
where \(W_0\) is the pretrained weight matrix and each \(\Delta_m\) corresponds to the edit for the \(m\)-th knowledge pair \((K_m, V_m')\). Now, we wish to perform the \(t\)-th edit for \((K_t, V_t')\). In the sequential setting, the new update must protect not only the pretrained knowledge \((K_p, V_p)\) but also all previously edited knowledge \(\{(K_m, V_m')\}_{m=1}^{t-1}\). This yields the following three-term objective:
\begin{equation}
    \begin{aligned}
        \mathcal{L}(\Delta_t) = \;
        &\underbrace{\| (W_{t-1} + \Delta_t) K_t - V_t' \|_F^2}_{\text{current edit}} + \underbrace{\lambda \| (W_{t-1} + \Delta_t) K_p - V_p \|_F^2}_{\text{pretrained knowledge}}
         \\
        &+ \underbrace{\sum_{m=1}^{t-1} \| (W_{t-1} + \Delta_t) K_m - V_m' \|_F^2}_{\text{past edits}}.
    \end{aligned}
    \label{eq:seq_obj}
\end{equation}
Since all past edits have been applied, we have $W_{t-1} K_m \approx V_m'$ for all $m < t$ and $W_{t-1} K_p \approx V_p$. Thus, the second and third terms in $\mathcal{L}(\Delta_t)$ can be simplified to $\lambda \| \Delta_t K_p \|_F^2 + \sum_{m=1}^{t-1} \| \Delta_t K_m \|_F^2$ \citep{fangalphaedit,liu2026betaedit}, and the overall objective admits a closed-form solution \citep{fangalphaedit,fanghippocampal,liu2026betaedit}:
\begin{equation}
\Delta_t = R_t K_t^\top \left( K_t K_t^\top + C_{t-1} \right)^{-1}, \quad C_{t-1} = \lambda K_p K_p^\top + \sum_{m=1}^{t-1} K_m K_m^\top,
\label{eq:seq_solution}
\end{equation}
where $R_t = V_t' - W_{t-1} K_t$ is the residual error of the current model on the new knowledge. Compared to batch editing, the only difference lies in replacing $C_0$ with $C_{t-1}$, which additionally imposes regularization on the previously edited knowledge.

\begin{table*}[t]
\centering
\caption{Batch editing performance on four graph classification datasets.
Results are reported as Mean $\pm$ Std.
\textbf{Bold} indicates the best performance, and
\underline{underline} indicates the second-best.
``Pre-edit'' is tested on the model before editing.}
\label{tab:batch_editing}
\resizebox{\linewidth}{!}{%
\begin{tabular}{lcccccccccccc}
\toprule
& \multicolumn{3}{c}{PROTEINS}
& \multicolumn{3}{c}{TRIANGLES}
& \multicolumn{3}{c}{COIL}
& \multicolumn{3}{c}{ENZYMES} \\
\cmidrule(lr){2-4} \cmidrule(lr){5-7}
\cmidrule(lr){8-10} \cmidrule(lr){11-13}
& Eff. & Loc. & Acc.
& Eff. & Loc. & Acc.
& Eff. & Loc. & Acc.
& Eff. & Loc. & Acc. \\
\midrule

\multicolumn{13}{c}{\textbf{Batch Size = 1}} \\
\midrule

Pre-edit
& $0.0\pm{\footnotesize0.0}$ & $100.0\pm{\footnotesize0.0}$ & $75.9\pm{\footnotesize0.0}$
& $0.0\pm{\footnotesize0.0}$ & $100.0\pm{\footnotesize0.0}$ & $90.0\pm{\footnotesize0.0}$
& $0.0\pm{\footnotesize0.0}$ & $100.0\pm{\footnotesize0.0}$ & $71.8\pm{\footnotesize0.0}$
& $0.0\pm{\footnotesize0.0}$ & $100.0\pm{\footnotesize0.0}$ & $53.3\pm{\footnotesize0.0}$ \\
\midrule

FT
& \best{$100.0\pm{\footnotesize0.0}$} & $67.3\pm{\footnotesize16.1}$ & $60.5\pm{\footnotesize18.1}$
& \best{$100.0\pm{\footnotesize0.0}$} & $54.5\pm{\footnotesize25.0}$ & $50.2\pm{\footnotesize27.5}$
& \best{$100.0\pm{\footnotesize0.0}$} & $42.1\pm{\footnotesize10.7}$ & $23.9\pm{\footnotesize13.0}$
& \best{$100.0\pm{\footnotesize0.0}$} & $34.2\pm{\footnotesize21.2}$ & $20.2\pm{\footnotesize24.1}$ \\
\addlinespace[2pt]

FT-L
& \best{$100.0\pm{\footnotesize0.0}$} & $72.2\pm{\footnotesize16.3}$ & $63.8\pm{\footnotesize15.2}$
& \best{$100.0\pm{\footnotesize0.0}$} & $57.5\pm{\footnotesize27.4}$ & $54.1\pm{\footnotesize25.3}$
& \best{$100.0\pm{\footnotesize0.0}$} & $48.5\pm{\footnotesize9.8}$ & $30.1\pm{\footnotesize11.2}$
& \best{$100.0\pm{\footnotesize0.0}$} & $40.2\pm{\footnotesize19.5}$ & $26.3\pm{\footnotesize21.0}$ \\
\addlinespace[2pt]

LoRA-L
& \best{$100.0\pm{\footnotesize0.0}$} & $71.6\pm{\footnotesize17.4}$ & $63.3\pm{\footnotesize16.0}$
& \best{$100.0\pm{\footnotesize0.0}$} & $62.8\pm{\footnotesize30.6}$ & $57.7\pm{\footnotesize28.9}$
& \best{$100.0\pm{\footnotesize0.0}$} & $47.9\pm{\footnotesize10.1}$ & $29.5\pm{\footnotesize11.6}$
& \best{$100.0\pm{\footnotesize0.0}$} & $39.5\pm{\footnotesize20.0}$ & $25.5\pm{\footnotesize21.5}$ \\
\midrule

EWC
& \second{$85.0\pm{\footnotesize35.7}$} & $83.2\pm{\footnotesize8.3}$ & $70.9\pm{\footnotesize5.2}$
& $89.0\pm{\footnotesize34.7}$ & $80.5\pm{\footnotesize12.0}$ & $78.6\pm{\footnotesize8.5}$
& $70.0\pm{\footnotesize28.5}$ & $88.5\pm{\footnotesize7.2}$ & $63.2\pm{\footnotesize4.8}$
& $72.0\pm{\footnotesize30.5}$ & $87.2\pm{\footnotesize10.8}$ & $48.4\pm{\footnotesize5.6}$ \\
\addlinespace[2pt]

GainLoRA
& $68.0\pm{\footnotesize46.7}$ & \second{$91.2\pm{\footnotesize4.3}$} & \second{$73.6\pm{\footnotesize2.2}$}
& $63.0\pm{\footnotesize48.3}$ & \second{$92.4\pm{\footnotesize6.7}$} & \second{$85.2\pm{\footnotesize5.9}$}
& $55.0\pm{\footnotesize40.2}$ & \second{$93.8\pm{\footnotesize3.9}$} & \second{$69.0\pm{\footnotesize2.0}$}
& $50.5\pm{\footnotesize42.6}$ & \second{$93.1\pm{\footnotesize6.0}$} & \second{$51.8\pm{\footnotesize5.2}$} \\
\addlinespace[2pt]

CompLoRA
& \best{$100.0\pm{\footnotesize0.0}$} & $79.2\pm{\footnotesize13.6}$ & $68.7\pm{\footnotesize12.2}$
& $92.0\pm{\footnotesize27.1}$ & $69.5\pm{\footnotesize13.1}$ & $65.8\pm{\footnotesize20.2}$
& $84.0\pm{\footnotesize12.5}$ & $67.0\pm{\footnotesize12.0}$ & $52.5\pm{\footnotesize10.5}$
& \second{$93.0\pm{\footnotesize14.3}$} & $73.2\pm{\footnotesize11.8}$ & $36.4\pm{\footnotesize10.2}$ \\
\midrule

GraphKE
& \best{$100.0\pm{\footnotesize0.0}$} & \best{$98.3\pm{\footnotesize1.2}$} & \best{$76.1\pm{\footnotesize1.5}$}
& \second{$96.0\pm{\footnotesize19.6}$} & \best{$97.7\pm{\footnotesize2.1}$} & \best{$89.9\pm{\footnotesize1.8}$}
& \second{$92.0\pm{\footnotesize0.0}$} & \best{$98.9\pm{\footnotesize1.2}$} & \best{$71.5\pm{\footnotesize1.5}$}
& $92.0\pm{\footnotesize27.2}$ & \best{$96.9\pm{\footnotesize2.2}$} & \best{$54.1\pm{\footnotesize3.1}$} \\

\midrule
\multicolumn{13}{c}{\textbf{Batch Size = 50}} \\
\midrule

Pre-edit
& $0.0\pm{\footnotesize0.0}$ & $100.0\pm{\footnotesize0.0}$ & $75.9\pm{\footnotesize0.0}$
& $0.0\pm{\footnotesize0.0}$ & $100.0\pm{\footnotesize0.0}$ & $90.0\pm{\footnotesize0.0}$
& $0.0\pm{\footnotesize0.0}$ & $100.0\pm{\footnotesize0.0}$ & $71.8\pm{\footnotesize0.0}$
& $0.0\pm{\footnotesize0.0}$ & $100.0\pm{\footnotesize0.0}$ & $53.3\pm{\footnotesize0.0}$ \\
\midrule

FT
& \best{$91.5\pm{\footnotesize6.2}$} & $32.8\pm{\footnotesize9.5}$ & $33.9\pm{\footnotesize7.5}$
& \best{$90.8\pm{\footnotesize4.0}$} & $64.5\pm{\footnotesize9.8}$ & $60.8\pm{\footnotesize11.2}$
& \best{$88.5\pm{\footnotesize5.2}$} & $45.7\pm{\footnotesize2.8}$ & $32.1\pm{\footnotesize4.8}$
& \best{$96.0\pm{\footnotesize0.0}$} & $62.0\pm{\footnotesize0.0}$ & $43.3\pm{\footnotesize0.4}$ \\
\addlinespace[2pt]

FT-L
& $89.0\pm{\footnotesize7.0}$ & $36.7\pm{\footnotesize8.2}$ & $40.1\pm{\footnotesize6.7}$
& \second{$84.2\pm{\footnotesize2.0}$} & $73.7\pm{\footnotesize12.0}$ & $68.5\pm{\footnotesize11.5}$
& \second{$83.5\pm{\footnotesize4.7}$} & $48.2\pm{\footnotesize2.3}$ & $36.5\pm{\footnotesize4.0}$
& \second{$91.0\pm{\footnotesize0.0}$} & $69.5\pm{\footnotesize0.0}$ & $48.6\pm{\footnotesize0.0}$ \\
\addlinespace[2pt]

LoRA-L
& \second{$90.2\pm{\footnotesize6.0}$} & $37.7\pm{\footnotesize7.3}$ & $42.4\pm{\footnotesize6.1}$
& $80.7\pm{\footnotesize2.0}$ & $69.3\pm{\footnotesize19.0}$ & $64.7\pm{\footnotesize18.3}$
& $80.1\pm{\footnotesize4.9}$ & $47.6\pm{\footnotesize2.4}$ & $35.8\pm{\footnotesize4.2}$
& $89.0\pm{\footnotesize0.0}$ & $65.2\pm{\footnotesize0.0}$ & $47.9\pm{\footnotesize0.0}$ \\
\midrule

EWC
& $72.5\pm{\footnotesize8.9}$ & $75.2\pm{\footnotesize7.7}$ & $68.7\pm{\footnotesize6.9}$
& $74.5\pm{\footnotesize12.4}$ & $84.4\pm{\footnotesize6.7}$ & $81.7\pm{\footnotesize3.9}$
& $65.8\pm{\footnotesize8.2}$ & $83.3\pm{\footnotesize6.5}$ & $61.5\pm{\footnotesize5.8}$
& $62.0\pm{\footnotesize0.0}$ & $86.6\pm{\footnotesize0.0}$ & $50.0\pm{\footnotesize0.0}$ \\
\addlinespace[2pt]

GainLoRA
& $44.5\pm{\footnotesize7.8}$ & \second{$85.9\pm{\footnotesize2.7}$} & \second{$72.4\pm{\footnotesize1.1}$}
& $37.8\pm{\footnotesize8.5}$ & \second{$90.3\pm{\footnotesize1.9}$} & \second{$88.9\pm{\footnotesize1.3}$}
& $20.8\pm{\footnotesize7.0}$ & \second{$90.5\pm{\footnotesize2.4}$} & \second{$68.6\pm{\footnotesize1.0}$}
& $34.0\pm{\footnotesize0.0}$ & \best{$89.5\pm{\footnotesize0.0}$} & \second{$52.6\pm{\footnotesize0.0}$} \\
\addlinespace[2pt]

CompLoRA
& $75.0\pm{\footnotesize6.2}$ & $62.7\pm{\footnotesize7.3}$ & $61.4\pm{\footnotesize8.7}$
& $68.0\pm{\footnotesize6.9}$ & $82.2\pm{\footnotesize9.1}$ & $83.7\pm{\footnotesize8.5}$
& $75.2\pm{\footnotesize5.6}$ & $67.8\pm{\footnotesize6.6}$ & $56.5\pm{\footnotesize7.8}$
& $83.0\pm{\footnotesize0.0}$ & $76.5\pm{\footnotesize0.0}$ & $48.2\pm{\footnotesize0.0}$ \\
\midrule

GraphKE
& $80.6\pm{\footnotesize1.0}$ & \best{$95.2\pm{\footnotesize1.2}$} & \best{$75.9\pm{\footnotesize0.4}$}
& $70.3\pm{\footnotesize13.1}$ & \best{$94.6\pm{\footnotesize1.0}$} & \best{$90.3\pm{\footnotesize0.3}$}
& $79.3\pm{\footnotesize1.0}$ & \best{$94.2\pm{\footnotesize1.7}$} & \best{$70.1\pm{\footnotesize0.4}$}
& $72.0\pm{\footnotesize0.0}$ & \second{$87.8\pm{\footnotesize0.0}$} & \best{$52.7\pm{\footnotesize0.0}$} \\

\bottomrule
\end{tabular}%
}
\end{table*}

\section{Experiments}
\label{sec:exp}
\subsection{Experimental Setup}
\label{sec:setup}

\subsubsection{Datasets and Pre-training}
We conduct experiments on eight publicly available datasets
covering three graph learning tasks: graph classification
(PROTEINS, TRIANGLES, COIL, and ENZYMES), node classification
(Cora and CiteSeer), and link prediction (Enron and SocialEvo).
Dataset statistics are provided in Appendix~\ref{app:data}.
The graph classification and node classification datasets
are obtained through PyTorch Geometric (PyG), while the link prediction datasets are obtained from
\citep{liu2023link}. For each dataset, we split the data into training, validation, and test sets with a ratio of 8:1:1, denoted as $\mathcal{D}_{\text{train}}$, $\mathcal{D}_{\text{val}}$, and $\mathcal{D}_{\text{test}}$, respectively. $\mathcal{D}_{\text{train}}$ is used for model training, while $\mathcal{D}_{\text{val}}$ is used for selecting the best epoch during training. Our GPS Graph Transformer backbone consists of $L=10$ layers, a hidden dimension of $128$, and $4$ attention heads. We train the model with a learning rate of $1\times10^{-3}$, a batch size of $32$, and a maximum of $200$ epochs, applying early stopping if the validation loss does not decrease for $5$ consecutive epochs.

After pre-training, since the model usually does not achieve perfect $100\%$ accuracy on $\mathcal{D}_{\text{train}}$, we identify the misclassified training samples as candidates for knowledge editing. Specifically, we randomly sample $M$ misclassified samples from $\mathcal{D}_{\text{train}}$ to form the editing set $\mathcal{D}_{\text{edit}}$. For locality testing, we randomly sample $N$ correctly classified samples from $\mathcal{D}_{\text{train}}$ as the locality set $\mathcal{D}_{\text{loc}}$, expecting that the model's predictions on these samples remain unchanged after editing. The remaining correctly classified training samples, denoted as $\mathcal{D}_p$, are used to perform causal mediation analysis (Section \ref{subsec:cma}) and to construct the preservation set $(K_p, V_p)$ (Section \ref{subsec:ke}). In addition to $\mathcal{D}_{\text{loc}}$, we also use $\mathcal{D}_{\text{test}}$ for locality testing, where we expect the model's overall accuracy to remain stable before and after editing. The specific values of $M$ and $N$ vary across datasets (e.g., $M=1000, N=3000$ for TRIANGLES); detailed settings are provided in Appendix \ref{app:data}.

\subsubsection{Baselines}

We compare our method against three state-of-the-art continual
learning approaches: \textbf{EWC}~\citep{kirkpatrick2017overcoming},
\textbf{GainLoRA}~\citep{liang2026gated}, and
\textbf{CompLoRA}~\citep{wang2026complementary}.
All three methods incorporate mechanisms to preserve pretrained
knowledge. Specifically, the preservation mechanisms of EWC and GainLoRA,
like GraphKE, rely on the preservation set $\mathcal{D}_p$,
whereas CompLoRA derives preservation information directly
from the pretrained weights $W_0$. Detailed descriptions of these baselines are provided in Appendix \ref{app:baseline}. We defer the comparison with replay-based post-hoc graph learning approaches to Appendix \ref{app:baseline}, as their settings are inconsistent with ours. These replay-based methods select a subset from $\mathcal{D}_p$ to jointly train with new knowledge, whereas our approach, EWC, GainLoRA, and CompLoRA require
training only on the new knowledge.

GraphKE edits the two most causally critical FFN layers identified
by our causal analysis, using the same balancing hyperparameter
$\lambda$ for both layers. The value of $\lambda$ used by GraphKE
is detailed in Appendix~\ref{app:ablation}. To provide a more comprehensive evaluation, we additionally
consider three baselines: (i) standard fine-tuning
(\textbf{FT}), (ii) standard fine-tuning restricted to the
two most causally critical FFN layers (\textbf{FT-L}), and
(iii) LoRA fine-tuning restricted to these two FFN layers
(\textbf{LoRA-L})~\citep{hu2022}.

\subsubsection{Evaluation Metrics}

We evaluate editing performance using three metrics:
editing efficacy (\textbf{Eff.}), locality (\textbf{Loc.}), and test accuracy (\textbf{Acc.}).
\textit{Eff.} measures the prediction accuracy on the edited
samples in $\mathcal{D}_{\mathrm{edit}}$, while \textit{Loc.} and
\textit{Acc.} measure the prediction accuracy on
$\mathcal{D}_{\mathrm{loc}}$ and $\mathcal{D}_{\mathrm{test}}$,
respectively. Since all samples in $\mathcal{D}_{\mathrm{loc}}$
are correctly classified before editing, \textit{Loc.} also
reflects the prediction agreement between the original and
edited models on this set. Beyond classification accuracy,
we further evaluate the preservation of predictive
distributions using the Kullback--Leibler (KL) and
Jensen--Shannon (JS) divergences between the predictive
distributions before and after editing. Lower divergence
indicates better preservation of the original predictive
behavior.

\subsubsection{Research Questions}
Our experimental investigation is guided by the following research questions:
\begin{enumerate}
    \item \textbf{RQ1:} How effective is GraphKE in both batch and sequential editing scenarios?
    \item \textbf{RQ2:} What factors influence the editing performance?
    \item \textbf{RQ3:} How does our method perform on graph foundation models?
\end{enumerate}

\subsection{Editing Performance (RQ1)}

We evaluate our method under two scenarios: (1) batch editing, where multiple samples are edited simultaneously; and (2) sequential editing, where samples arrive sequentially and each edit is applied immediately.

\subsubsection{Batch Editing Performance}

We evaluate our method under two batch sizes: \(1\) and \(50\). For each setting, we partition the editing set \(\mathcal{D}_{\text{edit}}\) into batches of the specified size. For each batch, we reset the model to its pretrained state \(f\), apply editing on that batch, and evaluate the post-edit model \(f'\). We report the mean and standard deviation across all batches for \textit{Eff.}, \textit{Loc.}, and \textit{Acc.}. 

\textbf{Experimental Results.} Table~\ref{tab:batch_editing} presents the results on four graph classification datasets, while Table~\ref{tab:node_link} presents the results on two node classification datasets and two link prediction datasets. We make several observations. First, full fine-tuning (FT) achieves perfect or near-perfect \textit{Eff.} but suffers from the worst locality, indicating severe overfitting to new knowledge and catastrophic forgetting of pretrained knowledge. By restricting updates to only the causally critical FFN layers, FT-L and LoRA-L effectively improve locality. Second, EWC, GainLoRA, and CompLoRA, which incorporate explicit knowledge preservation mechanisms, achieve better locality than FT, but often at the cost of lower efficacy—GainLoRA, for instance, shows notable efficacy drops. In contrast, GraphKE achieves a substantially better trade-off than baselines. On PROTEINS with batch size \(1\), it delivers \(100\%\) \textit{Eff.}, \(98.3\%\) \textit{Loc.}, and \(76.1\%\) \textit{Acc.}, confirming that our edits are surgically precise and highly localized. We further evaluate knowledge preservation using KL and JS divergences, with results reported in Appendix~\ref{app:result}. These results demonstrate the effectiveness of our knowledge locating–representation–editing framework for updating factual knowledge.

\begin{table}[t]
\centering
\caption{Batch editing performance on node classification and link prediction with a batch size of 1. Results are reported as mean percentages.}
\label{tab:node_link}
\begin{tabular}{cccccc}
\toprule
Task & Dataset & Method & Eff. & Loc. & Acc. \\
\midrule
\multirow{4}{*}{\shortstack{Node \\ Classification}}
& \multirow{2}{*}{Cora}
& FT & 100 & 25 & 24 \\
& & GraphKE & 99 & 99 & 85 \\
\cmidrule(lr){2-6}
& \multirow{2}{*}{CiteSeer}
& FT & 100 & 33 & 30 \\
& & GraphKE & 100 & 94 & 71 \\
\midrule
\multirow{4}{*}{\shortstack{Link\\ Prediction}}
& \multirow{2}{*}{Enron}
& FT & 100 & 61 & 63 \\
& & GraphKE & 96 & 94 & 85 \\
\cmidrule(lr){2-6}
& \multirow{2}{*}{SocialEvo}
& FT & 100 & 77 & 69 \\
& & GraphKE & 100 & 97 & 88 \\
\bottomrule
\end{tabular}
\end{table}
\begin{table*}[t]
\centering
\caption{Sequential editing performance on four graph classification datasets.}
\label{tab:sequential_editing}
\resizebox{\linewidth}{!}{%
\begin{tabular}{lcccccccccccc}
\toprule
& \multicolumn{3}{c}{PROTEINS}
& \multicolumn{3}{c}{TRIANGLES}
& \multicolumn{3}{c}{COIL}
& \multicolumn{3}{c}{ENZYMES} \\
\cmidrule(lr){2-4} \cmidrule(lr){5-7}
\cmidrule(lr){8-10} \cmidrule(lr){11-13}
& Suc. & Loc. & Acc.
& Suc. & Loc. & Acc.
& Suc. & Loc. & Acc.
& Suc. & Loc. & Acc. \\
\midrule

\multicolumn{13}{c}{\textbf{Editing Step = 10}} \\
\midrule

Pre-edit
& $0.0\pm{\footnotesize0.0}$ & $100.0\pm{\footnotesize0.0}$ & $75.9\pm{\footnotesize0.0}$
& $0.0\pm{\footnotesize0.0}$ & $100.0\pm{\footnotesize0.0}$ & $90.0\pm{\footnotesize0.0}$
& $0.0\pm{\footnotesize0.0}$ & $100.0\pm{\footnotesize0.0}$ & $71.8\pm{\footnotesize0.0}$
& $0.0\pm{\footnotesize0.0}$ & $100.0\pm{\footnotesize0.0}$ & $53.3\pm{\footnotesize0.0}$ \\
\midrule

FT
& $85.8\pm{\footnotesize16.5}$ & $49.1\pm{\footnotesize12.1}$ & $47.6\pm{\footnotesize10.4}$
& $34.4\pm{\footnotesize23.8}$ & $22.4\pm{\footnotesize7.1}$ & $20.8\pm{\footnotesize4.8}$
& $75.5\pm{\footnotesize14.2}$ & $52.3\pm{\footnotesize10.8}$ & $30.8\pm{\footnotesize9.2}$
& $30.0\pm{\footnotesize21.0}$ & $24.1\pm{\footnotesize6.5}$ & $22.5\pm{\footnotesize4.3}$ \\
\addlinespace[2pt]

FT-L
& \second{$88.2\pm{\footnotesize15.3}$} & $53.0\pm{\footnotesize11.5}$ & $51.4\pm{\footnotesize9.8}$
& $38.6\pm{\footnotesize22.0}$ & $28.0\pm{\footnotesize6.9}$ & $24.5\pm{\footnotesize4.5}$
& \second{$78.0\pm{\footnotesize13.5}$} & $56.5\pm{\footnotesize10.2}$ & $34.7\pm{\footnotesize8.8}$
& $34.2\pm{\footnotesize19.5}$ & $29.8\pm{\footnotesize6.2}$ & $26.2\pm{\footnotesize4.0}$ \\
\addlinespace[2pt]

LoRA-L
& $86.5\pm{\footnotesize15.9}$ & $54.8\pm{\footnotesize11.3}$ & $50.3\pm{\footnotesize10.0}$
& $37.0\pm{\footnotesize22.5}$ & $26.5\pm{\footnotesize6.5}$ & $23.6\pm{\footnotesize4.4}$
& $76.8\pm{\footnotesize13.8}$ & $58.2\pm{\footnotesize10.0}$ & $33.5\pm{\footnotesize9.0}$
& $32.8\pm{\footnotesize20.0}$ & $28.2\pm{\footnotesize5.8}$ & $25.0\pm{\footnotesize3.9}$ \\
\midrule

EWC
& $78.3\pm{\footnotesize22.6}$ & $66.2\pm{\footnotesize5.2}$ & $64.6\pm{\footnotesize4.8}$
& \second{$62.5\pm{\footnotesize22.1}$} & $65.2\pm{\footnotesize4.7}$ & $60.8\pm{\footnotesize4.1}$
& $68.5\pm{\footnotesize20.0}$ & $70.5\pm{\footnotesize4.8}$ & $59.0\pm{\footnotesize4.5}$
& \second{$67.8\pm{\footnotesize19.8}$} & $85.5\pm{\footnotesize4.3}$ & $51.0\pm{\footnotesize3.8}$ \\
\addlinespace[2pt]

GainLoRA
& $62.4\pm{\footnotesize24.2}$ & \second{$81.7\pm{\footnotesize4.4}$} & \second{$70.8\pm{\footnotesize3.9}$}
& $45.5\pm{\footnotesize20.2}$ & \second{$85.2\pm{\footnotesize2.7}$} & \second{$82.1\pm{\footnotesize2.5}$}
& $54.8\pm{\footnotesize21.8}$ & \second{$81.8\pm{\footnotesize4.0}$} & \second{$67.5\pm{\footnotesize3.6}$}
& $40.2\pm{\footnotesize18.2}$ & \second{$90.5\pm{\footnotesize2.5}$} & \best{$53.2\pm{\footnotesize2.2}$} \\
\addlinespace[2pt]

CompLoRA
& $80.6\pm{\footnotesize17.4}$ & $61.8\pm{\footnotesize10.1}$ & $58.6\pm{\footnotesize8.0}$
& $45.7\pm{\footnotesize16.2}$ & $47.8\pm{\footnotesize6.1}$ & $36.5\pm{\footnotesize4.2}$
& $70.8\pm{\footnotesize15.6}$ & $65.8\pm{\footnotesize9.2}$ & $42.5\pm{\footnotesize7.2}$
& $40.5\pm{\footnotesize14.5}$ & $51.0\pm{\footnotesize5.5}$ & $39.2\pm{\footnotesize3.8}$ \\
\midrule

GraphKE
& \best{$100.0\pm{\footnotesize0.0}$} & \best{$94.4\pm{\footnotesize3.1}$} & \best{$74.9\pm{\footnotesize1.7}$}
& \best{$85.6\pm{\footnotesize14.5}$} & \best{$95.5\pm{\footnotesize1.6}$} & \best{$88.3\pm{\footnotesize0.8}$}
& \best{$88.0\pm{\footnotesize3.0}$} & \best{$96.7\pm{\footnotesize2.0}$} & \best{$70.9\pm{\footnotesize1.5}$}
& \best{$80.0\pm{\footnotesize5.0}$} & \best{$94.0\pm{\footnotesize1.5}$} & \second{$53.0\pm{\footnotesize1.0}$} \\

\midrule
\multicolumn{13}{c}{\textbf{Editing Step = 100 (50 for ENZYMES)}} \\
\midrule

Pre-edit
& $0.0\pm{\footnotesize0.0}$ & $100.0\pm{\footnotesize0.0}$ & $75.9\pm{\footnotesize0.0}$
& $0.0\pm{\footnotesize0.0}$ & $100.0\pm{\footnotesize0.0}$ & $90.0\pm{\footnotesize0.0}$
& $0.0\pm{\footnotesize0.0}$ & $100.0\pm{\footnotesize0.0}$ & $71.8\pm{\footnotesize0.0}$
& $0.0\pm{\footnotesize0.0}$ & $100.0\pm{\footnotesize0.0}$ & $53.3\pm{\footnotesize0.0}$ \\
\midrule

FT
& $59.6\pm{\footnotesize14.2}$ & $42.4\pm{\footnotesize12.9}$ & $51.4\pm{\footnotesize11.6}$
& $27.6\pm{\footnotesize10.9}$ & $15.4\pm{\footnotesize5.2}$ & $15.3\pm{\footnotesize4.2}$
& $58.2\pm{\footnotesize12.5}$ & $45.6\pm{\footnotesize11.5}$ & $34.2\pm{\footnotesize10.3}$
& $29.8\pm{\footnotesize9.8}$ & $16.8\pm{\footnotesize4.8}$ & $16.5\pm{\footnotesize3.8}$ \\
\addlinespace[2pt]

FT-L
& \second{$66.5\pm{\footnotesize13.1}$} & $46.1\pm{\footnotesize11.9}$ & $54.0\pm{\footnotesize10.5}$
& $31.0\pm{\footnotesize10.1}$ & $20.1\pm{\footnotesize4.8}$ & $18.0\pm{\footnotesize3.9}$
& \second{$61.8\pm{\footnotesize11.6}$} & $49.3\pm{\footnotesize10.8}$ & $37.0\pm{\footnotesize9.5}$
& $33.5\pm{\footnotesize9.0}$ & $21.6\pm{\footnotesize4.4}$ & $19.2\pm{\footnotesize3.5}$ \\
\addlinespace[2pt]

LoRA-L
& $64.2\pm{\footnotesize13.8}$ & $47.9\pm{\footnotesize12.0}$ & $54.9\pm{\footnotesize10.9}$
& $33.2\pm{\footnotesize9.7}$ & $19.3\pm{\footnotesize5.0}$ & $17.4\pm{\footnotesize4.0}$
& $59.8\pm{\footnotesize12.0}$ & $51.0\pm{\footnotesize10.5}$ & $37.8\pm{\footnotesize9.8}$
& $35.8\pm{\footnotesize8.6}$ & $20.8\pm{\footnotesize4.6}$ & $18.6\pm{\footnotesize3.6}$ \\
\midrule

EWC
& $61.8\pm{\footnotesize12.8}$ & $61.0\pm{\footnotesize5.1}$ & $62.7\pm{\footnotesize4.6}$
& \second{$60.6\pm{\footnotesize16.5}$} & $52.6\pm{\footnotesize7.0}$ & $51.5\pm{\footnotesize5.4}$
& $57.5\pm{\footnotesize11.5}$ & $73.2\pm{\footnotesize4.8}$ & $54.8\pm{\footnotesize4.2}$
& \second{$56.5\pm{\footnotesize9.8}$} & $76.8\pm{\footnotesize3.5}$ & \best{$55.6\pm{\footnotesize3.0}$} \\
\addlinespace[2pt]

GainLoRA
& $55.4\pm{\footnotesize14.6}$ & \second{$75.7\pm{\footnotesize3.7}$} & \second{$69.8\pm{\footnotesize4.2}$}
& $38.6\pm{\footnotesize16.9}$ & \second{$75.6\pm{\footnotesize4.7}$} & \second{$74.0\pm{\footnotesize4.4}$}
& $57.2\pm{\footnotesize13.0}$ & \second{$76.6\pm{\footnotesize3.4}$} & \second{$61.2\pm{\footnotesize3.8}$}
& $35.0\pm{\footnotesize5.2}$ & \second{$80.6\pm{\footnotesize1.3}$} & $51.6\pm{\footnotesize1.0}$ \\
\addlinespace[2pt]

CompLoRA
& $60.3\pm{\footnotesize13.4}$ & $57.2\pm{\footnotesize10.2}$ & $55.3\pm{\footnotesize7.1}$
& $46.7\pm{\footnotesize8.2}$ & $31.2\pm{\footnotesize4.1}$ & $29.7\pm{\footnotesize3.9}$
& $56.0\pm{\footnotesize12.0}$ & $61.2\pm{\footnotesize9.4}$ & $39.0\pm{\footnotesize6.5}$
& $43.5\pm{\footnotesize7.5}$ & $33.8\pm{\footnotesize3.8}$ & $32.0\pm{\footnotesize3.5}$ \\
\midrule

GraphKE
& \best{$76.0\pm{\footnotesize9.7}$} & \best{$88.4\pm{\footnotesize4.3}$} & \best{$75.8\pm{\footnotesize1.3}$}
& \best{$72.5\pm{\footnotesize7.4}$} & \best{$94.5\pm{\footnotesize0.8}$} & \best{$88.1\pm{\footnotesize0.6}$}
& \best{$71.0\pm{\footnotesize7.7}$} & \best{$81.6\pm{\footnotesize5.3}$} & \best{$69.6\pm{\footnotesize1.2}$}
& \best{$66.5\pm{\footnotesize6.5}$} & \best{$84.5\pm{\footnotesize1.2}$} & \second{$52.1\pm{\footnotesize0.6}$} \\

\bottomrule
\end{tabular}%
}
\end{table*}

\subsubsection{Sequential Editing Performance}

We further evaluate our method under a more challenging sequential setting, where 100 samples are edited one by one without resetting the model. At each editing step, we evaluate  \textit{Loc.} on $\mathcal{D}_{\text{loc}}$, \textit{Acc.} on $\mathcal{D}_{\text{test}}$, and \textit{Eff.} on all previously edited samples.

\textbf{Experimental Results.} We report the average performance and standard deviation over the first 10 steps and over all 100 steps. For ENZYMES, the maximum number of
editing steps is capped at 50, matching the size of its edit set. Table~\ref{tab:sequential_editing} presents the results on four graph classification datasets. We observe that methods without knowledge preservation mechanisms (FT, FT-L, LoRA-L) perform poorly in this setting. Even at step 10, their efficacy and locality have already degraded substantially; by step 100, they have largely forgotten both previously edited knowledge and the original pretrained knowledge. In contrast, methods with explicit preservation mechanisms exhibit a clear advantage—their performance degrades much more gracefully and stably. GraphKE consistently achieves the best performance across all metrics: it attains \(100\%\) \textit{Eff.}, \(94.4\%\) \textit{Loc.}, and \(74.9\%\) \textit{Acc.} on PROTEINS at step 10, and maintains high efficacy and locality even after 100 steps. For completeness, we plot the full performance  trajectory from step 1 to 100 for PROTEINS and TRIANGLES in Appendix \ref{app:result}.
\begin{table}[t]
\centering
\caption{One-shot editing performance on GFMs. ``Z. Acc.'' refers to the cross-domain zero-shot performance.}
\label{tab:gfm_k1}
\footnotesize
% \resizebox{\linewidth}{!}{%
\begin{tabular}{cccccc}
\toprule
Dataset & Method & Eff. & Acc. & Z. Acc. \\
\midrule
\multirow{5}[0]{*}{\rotatebox[origin=c]{90}{PROTEINS}} 
 & Zero Shot  & $100.0\pm{\footnotesize0.0}$ & $59.8\pm{\footnotesize5.2}$ & $23.7\pm{\footnotesize7.9}$ \\
\cmidrule(lr){2-5}
 & FT          & \best{$100.0\pm{\footnotesize0.0}$} & $61.2\pm{\footnotesize7.1}$ & $18.7\pm{\footnotesize6.2}$ \\
 & EWC         & \second{$88.1\pm{\footnotesize6.3}$} & \second{$62.3\pm{\footnotesize6.3}$} & $21.8\pm{\footnotesize5.2}$ \\
 & GainLoRA    & $65.8\pm{\footnotesize7.6}$ & $61.5\pm{\footnotesize7.4}$ & \second{$23.3\pm{\footnotesize7.5}$} \\
 & GraphKE     & \best{$100.0\pm{\footnotesize0.0}$} & \best{$64.6\pm{\footnotesize5.8}$} & \best{$23.7\pm{\footnotesize7.0}$} \\
\midrule
\multirow{5}[0]{*}{\rotatebox[origin=c]{90}{TRIANGLES}} 
 & Zero Shot  & $100.0\pm{\footnotesize0.0}$ & $23.7\pm{\footnotesize7.9}$ & $59.8\pm{\footnotesize5.2}$ \\
 \cmidrule(lr){2-5}
 & FT          & \best{$100.0\pm{\footnotesize0.0}$} & $25.3\pm{\footnotesize8.1}$ & $55.6\pm{\footnotesize5.1}$ \\
 & EWC         & $82.4\pm{\footnotesize7.9}$ & \second{$27.2\pm{\footnotesize9.3}$} & $58.0\pm{\footnotesize5.9}$ \\
 & GainLoRA    & $57.9\pm{\footnotesize10.2}$ & $25.0\pm{\footnotesize6.7}$ & \second{$59.1\pm{\footnotesize5.0}$} \\
 & GraphKE     & \second{$85.8\pm{\footnotesize4.5}$} & \best{$29.8\pm{\footnotesize7.9}$} & \best{$59.6\pm{\footnotesize4.7}$} \\
\bottomrule
\end{tabular}%
% }
\end{table}
\subsection{Ablation Study (RQ2)}

We conduct ablation experiments to investigate factors influencing GraphKE's performance, focusing on two aspects: (1) the impact of edited modules and layers, and (2) the impact of used GNN backbone architecture. Additional factors, including the impact of edited nodes, the balancing hyperparameter $\lambda$, and the number of edited layers, are deferred to Appendix \ref{app:ablation}.

\subsubsection{Impact of Edited Modules and Layers}

\begin{figure}[t!]
    \centering
    \includegraphics[width=0.48\textwidth]{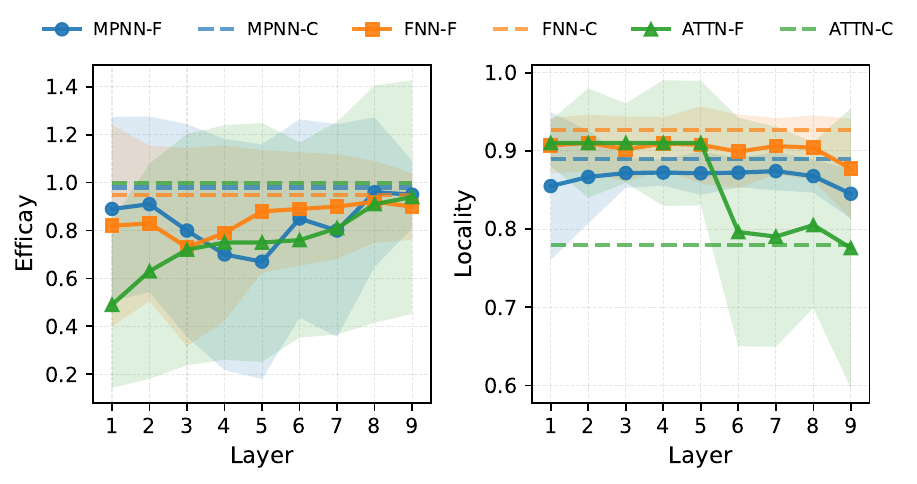}
\caption{Module-wise editing performance comparison between fixed-layer ("-F") and critical-layer ("-C") selection across FFN, MPNN, and ATTN modules. Locality is reported as the average of \textit{Loc.} and \textit{Acc.}}
    \label{fig:module_layer_ke}
\end{figure}

GraphKE edits the 2 most causally critical FFN layers. To assess the effectiveness of this design, we experiment with editing different modules—specifically, FFN, MPNN, and ATTN—and within each module, we edit all consecutive layer pairs $\{(1,2), (2,3), \dots, (9,10)\}$, resulting in 9 fixed-layer editing configurations per module.\footnote{For MPNN, we edit its internal FNN; for ATTN, we edit its output projection layer.} Figure~\ref{fig:module_layer_ke} presents the results across all modules and layer pairs. Experiments are conducted on TRIANGLES under the batch editing setting with batch size $1$. Our key findings are twofold. First, editing the FFN module yields the best performance, achieving both high edit efficacy and locality; MPNN also shows competitive results owing to its internal FNN, while editing ATTN substantially degrades locality, which can be attributed to its low discriminability, consistent with our analysis in Section \ref{sec:loc}. Second, fixed-layer editing underperforms critical-layer editing, confirming that targeting critical layers enables more precise and effective edits.

\subsubsection{Impact of GNN Architecture}

\begin{figure}[t]
    \centering
    \includegraphics[width=0.48\textwidth]{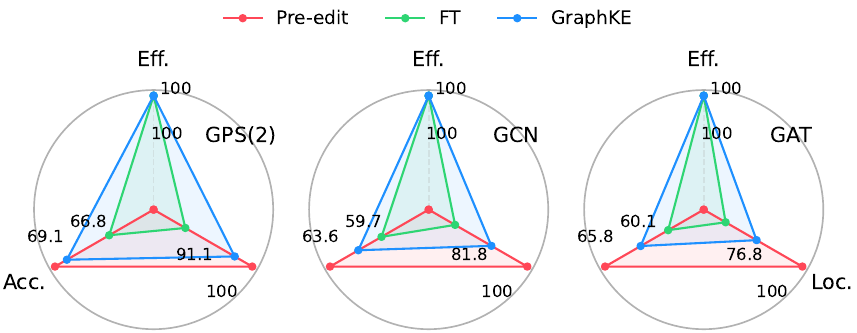}
\caption{Editing performance across different GNN backbone architectures. Numbers show pre-edit and GraphKE post-edit performance.}
    \label{fig:ablation_backbone}
\end{figure}

We further examine whether GraphKE's success is specific to the 10-layer GPS Graph Transformer used in our main experiments. To this end, we train three additional backbones: 2-layer GCN and GAT (deeper variants lead to degraded training performance), and a 2-layer GPS Graph Transformer. Figure~\ref{fig:ablation_backbone} reports the results on PROTEINS under the batch editing setting with batch size $1$. Unsurprisingly, performance is sensitive to the backbone architecture: when the model has fewer layers, its capacity is more limited, and editing is more prone to interfering with unrelated knowledge.
\subsection{Performance on GFMs (RQ3)}

Graph foundation models (GFMs) aim to learn transferable representations from diverse graph data for downstream tasks such as few-shot prediction. To evaluate our method in this scenario, we pre-train a Graph Transformer on the combined training sets of PROTEINS and TRIANGLES using the TIG framework \citep{zhao2026towards} (see Appendix \ref{app:result} for training details). After pre-training, we use the few-shot training set as the edit set to inject new knowledge into the GFM. We also include a zero-shot baseline, which performs classification by comparing test sample representations against the few-shot samples via nearest-neighbor matching.

Table~\ref{tab:gfm_k1} reports the results under the one-shot setting, showing accuracy on the edit set (\textit{Eff.}) and test set (\textit{Acc.}). Results under the 3-shot and 5-shot settings are shown in Appendix \ref{app:result}.  FT achieves the highest \textit{Eff.} but suffers from severe overfitting, leading to poor generalization on the test set. In contrast, GraphKE substantially outperforms all baselines in both \textit{Eff.} and \textit{Acc.}. We attribute this to our method's ability to incorporate task-specific knowledge while effectively preserving the general knowledge encoded in the foundation model, thus achieving better generalization. To validate this, we evaluate the GFM's cross-domain zero-shot performance after editing. Specifically, after editing the GFM using the few-shot samples from PROTEINS, we evaluate its zero-shot performance on TRIANGLES, and vice versa. We denote this metric as \textit{Z. Acc.}. As shown in the last column of Table~\ref{tab:gfm_k1}, GraphKE preserves cross-domain zero-shot performance almost intact, whereas baselines suffer substantial degradation.

\section{Conclusion and Limitations}
\label{sec:conclusion}

We propose GraphKE, a framework for post-hoc graph learning on Graph Transformers that enables precise, surgery-level knowledge updates while preserving unrelated pre-trained and pre-edited knowledge. We demonstrate its effectiveness through extensive experiments on batch editing, sequential editing, and applications to graph foundation models. Notably, GraphKE is designed as a flexible framework; specific batch or sequential editing algorithms can be readily replaced with more advanced ones as they emerge \citep{liu2026betaedit,fangalphaedit}.

We acknowledge several limitations of our work. First, editing effectiveness degrades as batch size increases (Table \ref{tab:batch_editing}), due to the knowledge conflict problem inherent to the KE domain \citep{dai2025eamet,dong2025memit}. This makes GraphKE less suitable for large-scale batch editing scenarios, where traditional fine-tuning may become the preferred alternative. Nevertheless, for sequential editing tasks, GraphKE stands out as the most effective approach among all competitors, demonstrating clear advantages in scenarios requiring lightweight, incremental knowledge updates. Second, our current framework focuses on editing individual samples and does not explicitly consider whether editing effects can generalize to related samples. Specifically, given two samples $(x,y)$ and $(x',y)$ in the editing set $\mathcal{D}_{\text{edit}}$  that share the same label $y$, we leave
open whether editing $(x,y)$ can also enable the model to
correctly predict the label of $x'$ as $y$, without explicitly
editing the latter. Investigating such editing generalization is an important direction for future work. Third, due to the limited scope of our experiments, some of our findings (e.g., editing FNN is most effective) may not generalize to other datasets or tasks. However, we emphasize that our overall pipeline—consisting of knowledge localization, representation, and editing—remains broadly applicable.

\bibliographystyle{ACM-Reference-Format}
\bibliography{ref}

\appendix
\begin{table*}[t!]
\centering
\small
\caption{Statistics of datasets used in experiments.}
\label{tab:dataset_stats}
\begin{tabular}{lcccccccc}
\toprule
\textbf{Dataset} & \textbf{\#Graphs} & \textbf{Train/Val/Test} & \textbf{\#Classes} & \textbf{Avg. Nodes} & \textbf{Avg. Edges} & \textbf{Feat. Dim.} & \textbf{Edit Set Size ($M$)} & \textbf{Locality Set Size ($N$)} \\
\midrule
PROTEINS  & 1,113  & 890 / 111 / 112  & 4    & 39.06 & 72.82 & 4    & 100  & 300  \\
TRIANGLES & 45,000 & 36,000 / 4,500 / 4,500 & 10   & 20.85 & 32.74 & 1    & 1000 & 3000 \\
COIL     & 3,900 & 3,120 / 390 / 390 & 100    & 21.54 & 54.24 & 2    & 300 & 900 \\
ENZYMES   & 600    & 480 / 60 / 60         & 6    & 32.63 & 62.14 & 50   & 50  & 150 \\
Cora      & 1 & 2,166 / 272 / 270 & 7 & 2,708 & 10,556 & 1,433 & 100 & 300 \\
CiteSeer  & 1 & 2,661 / 333 / 333 & 6 & 3,327 & 9,104 & 3,703 & 100 & 300 \\
Enron     & 1 & 4,000 / 500 / 500 & 2 & 82 & 5,000 & 32 & 100 & 300 \\
SocialEvo & 1 & 4,000 / 500 / 500 & 2 & 55 & 5,000 & 172 & 100 & 300 \\
\bottomrule
\end{tabular}
\end{table*}

\section{Additional Experiments}
\label{app:add_exp}
\subsection{Datasets and Pretraining Details}
\label{app:data}

Dataset statistics for each dataset are summarized in Table~\ref{tab:dataset_stats}. For each dataset, we split the data into training, validation, and test sets with a ratio of 8:1:1, denoted as $\mathcal{D}_{\text{train}}$, $\mathcal{D}_{\text{val}}$, and $\mathcal{D}_{\text{test}}$, respectively. The specific split sizes for each dataset are reported in Table~\ref{tab:dataset_stats}. $\mathcal{D}_{\text{train}}$ is used for model training, while $\mathcal{D}_{\text{val}}$ is used for selecting the best epoch during training.

Unless otherwise specified, our GPS Graph Transformer backbone is stacked with $L=10$ layers, uses a hidden dimension of $128$, and employs $4$ attention heads. We train the model with a learning rate of $1\times10^{-3}$, a batch size of $32$, a weight decay of $5e-4$, a dropout of $0.1$, and a maximum of $200$ epochs, applying early stopping if the validation loss does not decrease for $5$ consecutive epochs.

After pre-training, since the model usually does not achieve $100\%$ accuracy on $\mathcal{D}_{\text{train}}$, we identify the misclassified training samples as candidates for knowledge editing. Specifically, we randomly sample $M$ misclassified samples from $\mathcal{D}_{\text{train}}$ to form the editing set $\mathcal{D}_{\text{edit}}$. For locality testing, we randomly sample $N$ correctly classified samples from $\mathcal{D}_{\text{train}}$ as the locality set $\mathcal{D}_{\text{loc}}$, expecting that the model's predictions on these samples remain unchanged after editing. The remaining correctly classified training samples, denoted as $\mathcal{D}_p$, are used to construct the preservation set $(K_p, V_p)$. In addition to $\mathcal{D}_{\text{loc}}$, we also use $\mathcal{D}_{\text{test}}$ for locality evaluation, where we expect the model's accuracy to remain unchanged before and after editing. The values of $M$ and $N$ vary across datasets depending on their scale; detailed settings are provided in Table~\ref{tab:dataset_stats}.

\subsection{Compared Baselines}
\label{app:baseline}
\begin{table*}[t!]
\centering
\caption{Performance comparison of replay-based baselines under different memory sizes $|\mathcal{M}|$ across two datasets. Higher Eff., Loc., and Acc.\ are better; lower P.\ Time (process time) and E.\ Time (edit time) are better. Time is measured in seconds.}
\label{tab:replay_sensitivity}
\small
\setlength{\tabcolsep}{4pt}
\begin{tabular}{ll|ccccc|ccccc|ccccc}
\toprule
\multirow{2}{*}{Dataset} & \multirow{2}{*}{Method} & \multicolumn{5}{c|}{$|\mathcal{M}| = 1$} & \multicolumn{5}{c|}{$|\mathcal{M}| = 10$} & \multicolumn{5}{c}{$|\mathcal{M}| = 100$} \\
\cmidrule(lr){3-7} \cmidrule(lr){8-12} \cmidrule(lr){13-17}
 & & Eff. & Loc. & Acc. & P.\ Time & E.\ Time & Eff. & Loc.& Acc. & P.\ Time & E.\ Time & Eff. & Loc. & Acc. & P.\ Time & E.\ Time \\
\midrule
\multirow{3}{*}{PROTEINS} 
& PUMA   & 100.0 & 72.1 & 68.3 & 12.4 & 14.8 & 87.6 & 88.8 & 73.6 & 38.7 & 20.2 & 71.0 & 94.2 & 75.4 & 142.6 & 100.5 \\
& DMSG   & 100.0 & 69.5 & 65.1 & 14.8 & 14.3 & 85.0 & 90.4 & 74.2 & 45.3 & 25.6 & 66.0 & 95.7 & 76.5 & 168.9 & 105.8 \\
& GraphKE& 100.0 & 98.3 & 76.1 & 3.4  & 15.4 & 100.0& 98.3 & 76.1 & 3.4  & 15.4 & 100.0& 98.3 & 76.1 & 3.4   & 15.4 \\
\midrule
\multirow{3}{*}{TRIANGLES}
& PUMA   & 86.0 & 70.6 & 66.8 & 145.8 & 19.5  & 67.0 & 92.0 & 84.1 & 469.4 & 31.3 & 41.0 & 95.5 & 86.3 & 1714.2 & 118.4 \\
& DMSG   & 81.0 & 67.9 & 63.5 & 190.4 & 19.2 & 61.0 & 91.3 & 83.8 & 578.9 & 28.7 & 33.0 & 96.4 & 87.9 & 2190.7 &125.6 \\
& GraphKE& 96.0 & 97.7 & 89.9 & 32.0  & 14.1  & 96.0 & 97.7 & 89.9 & 32.0  & 14.1  & 96.0 & 97.7 & 89.9 & 32.0   & 14.1 \\
\bottomrule
\end{tabular}
\end{table*}
% \begin{table*}[h]
% \centering
% \caption{Performance comparison of replay-based baselines under different editing steps across two datasets. Higher Eff., Loc., and Acc.\ are better; lower Time is better.}
% \label{tab:editing_step_sensitivity}
% \small
% \setlength{\tabcolsep}{5pt}
% \begin{tabular}{ll|cccc|cccc}
% \toprule
% \multirow{2}{*}{Dataset} & \multirow{2}{*}{Method} & \multicolumn{4}{c|}{Editing Step = 10} & \multicolumn{4}{c}{Editing Step = 100} \\
% \cmidrule(lr){3-6} \cmidrule(lr){7-10}
%  & & Eff. & Loc. & Acc. & Time & Eff. & Loc. & Acc. & Time \\
% \midrule
% \multirow{3}{*}{PROTEINS} 
%  & PUMA   & 100.0 & 72.1 & 68.3 & 12.4  & 87.6 & 88.8 & 73.6 & 38.7 \\
%  & DMSG   & 100.0 & 69.5 & 65.1 & 14.8  & 85.0 & 90.4 & 74.2 & 45.3 \\
%  & GraphKE& 100.0 & 94.4 & 74.9 & 3.4   & 100.0& 98.3 & 76.1 & 3.4  \\
% \midrule
% \multirow{3}{*}{TRIANGLES}
%  & PUMA   & 86.0 & 70.6 & 66.8 & 145.8 & 67.0 & 92.0 & 84.1 & 469.4 \\
%  & DMSG   & 81.0 & 67.9 & 63.5 & 190.4 & 61.0 & 91.3 & 83.8 & 578.9 \\
%  & GraphKE& 96.0 & 97.7 & 89.9 & 32.0  & 96.0 & 97.7 & 89.9 & 32.0 \\
% \bottomrule
% \end{tabular}
% \end{table*}

In the main text, we have introduced several straightforward baselines including FT, FT-L, and LoRA-L. Here, we provide detailed descriptions of the additional baselines used in our experiments. For continual learning methods, \textbf{EWC}~\citep{kirkpatrick2017overcoming} computes parameter importance via the Fisher information matrix and incorporates it as a regularization term during optimization on new samples. \textbf{GainLoRA}~\citep{liang2026gated} extends LoRA with a gating mechanism that selectively activates modules for new knowledge while deactivating them for old knowledge to preserve locality. \textbf{CompLoRA}~\citep{wang2026complementary} identifies critical directions of the weight matrix $W$ for pretrained knowledge and restricts updates to less important directions; notably, it operates solely on $W$ without requiring access to pretrained data $\mathcal{D}_p$. Similar to our GraphKE, both EWC and GainLoRA leverage $\mathcal{D}_p$ to obtain pretrained knowledge.

We additionally compare against two state-of-the-art replay-based methods: \textbf{PUMA~\citep{Liu2023PUMAEC}}  and \textbf{DMSG~\citep{Qiao2024TowardsCR}}. PUMA is a continual node classification framework that synthesizes edge-free replay graphs via distribution matching. To adapt it for graph classification, we introduce three modifications: (i) we replace its node-level Maximum Mean Discrepancy (MMD) with a graph-level counterpart computed on readout-pooled representations, aligning global semantics rather than local neighborhoods; (ii) unlike PUMA's edge-free synthesis, we preserve explicit topological structures by initializing synthetic graphs from real samples and optimizing only their node features, which avoids the combinatorial complexity of edge generation; (iii) we augment the objective with a variance matching term to explicitly maintain intra-class structural diversity, preventing mode collapse in the replay buffer. DMSG relies on heuristic buffer selection and variational generative replay for node sequences. For graph classification, we make the following adaptations: (i) we store entire graphs in the buffer and apply the variational layer to graph-level readout representations, rather than node-level features; (ii) we replace the node discriminator with a graph-embedding discriminator and model inter-graph relationships through label-conditioned reconstruction at the graph level; (iii) we incorporate classifier head expansion and adopt joint training on the replay buffer, where synthetic graphs are diversified via the variational generator to enhance robustness.

Since replay-based methods maintain a small subset of representative graphs selected from the entire pretrained graphs, the memory size——i.e., the number of stored graphs per class——is a critical hyperparameter governing both efficiency and effectiveness. Table~\ref{tab:replay_sensitivity} presents the performance of PUMA and DMSG under varying memory sizes ($|\mathcal{M}| \in \{1, 10, 100\}$ per class) in the batch editing setting with a batch size of 1. In addition to the standard metrics (\textit{Eff.}, \textit{Loc.}, and \textit{Acc.}), we report two temporal metrics: (1) \textit{Process Time}, which measures the time required to select representative graphs for replay (for GraphKE, this corresponds to the sampling time of $K_p$ and $V_p$); and (2) \textit{Edit Time}, which measures the time required to edit a new sample. As shown, when $|\mathcal{M}|=1$, the limited number of replay samples leads to poor locality but high  efficacy. As the replay size increases, locality improves at the cost of reduced efficacy. In terms of computational efficiency, selecting high-quality knowledge from pretrained data is highly time-consuming for both replay-based methods, where the \textit{Process Time} increases with $|\mathcal{M}|$. In contrast, our method employs  $K_p$ and $V_p$ (i.e., the input and output of the edited weight $W$) as proxies for pretrained knowledge. This process requires only a single forward pass through the model, resulting in negligible computational overhead. As for \textit{Edit Time}, our method requires training only on the edited samples, consistent with the baselines used in the main text. Replay-based methods, however, necessitate joint training with memory samples, causing the edit time to scale with the memory size.

\begin{figure*}[htbp]
    \centering
    \includegraphics[width=0.95\textwidth]{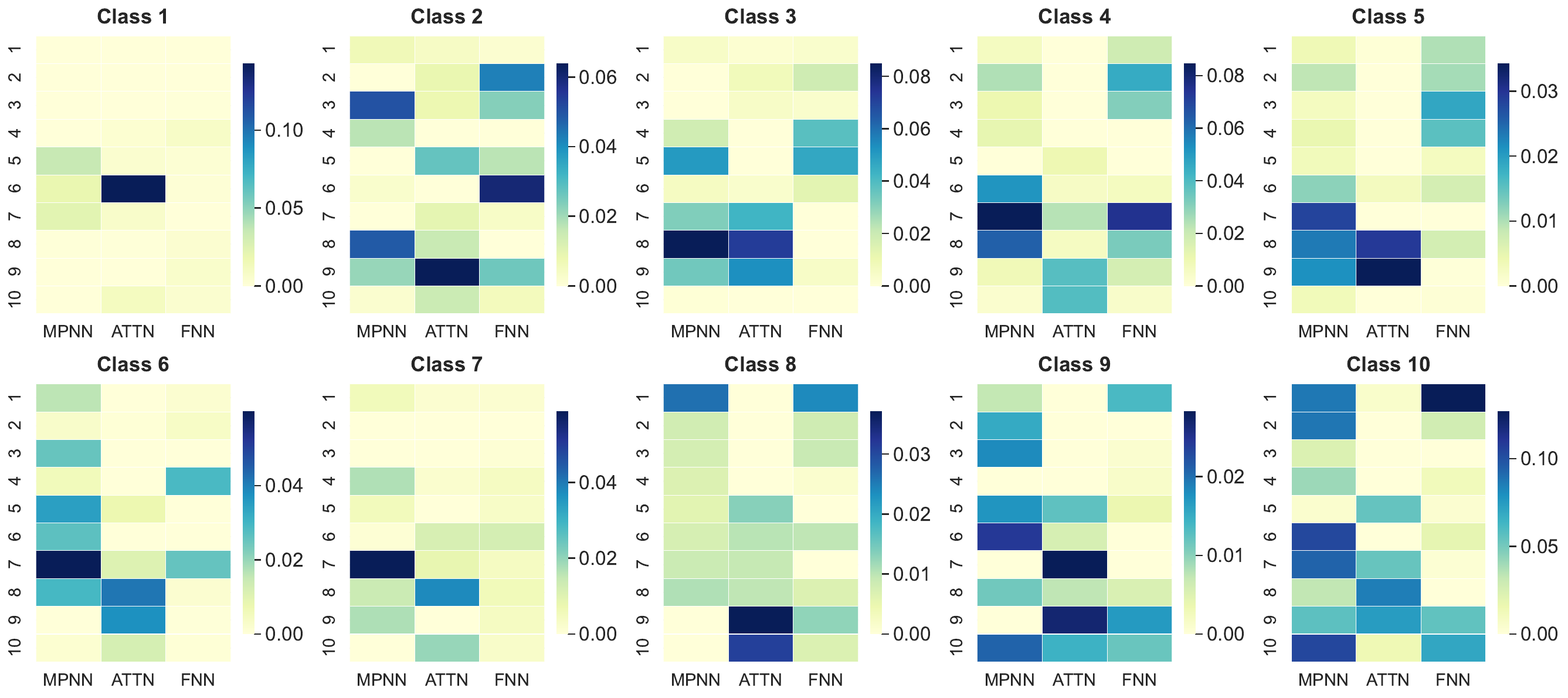}
\caption{Intra-class variance of recovery effects across modules and layers on the TRIANGLES dataset.}
    \label{fig:tri_var}
\end{figure*}
\begin{figure*}[htbp]
    \centering
    \includegraphics[width=0.95\textwidth]{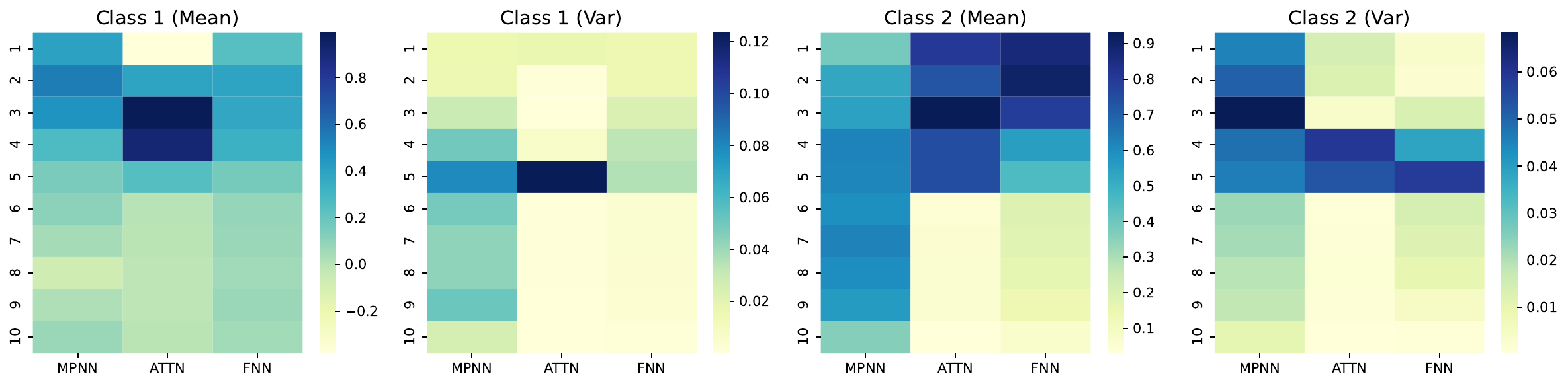}
    \caption{Class-wise mean and intra-class variance of recovery effects across modules and layers on the PROTEINS dataset.}
    \label{fig:cma_pro}
\end{figure*}
\begin{figure*}[htbp]
    \centering
    \includegraphics[width=0.95\textwidth]{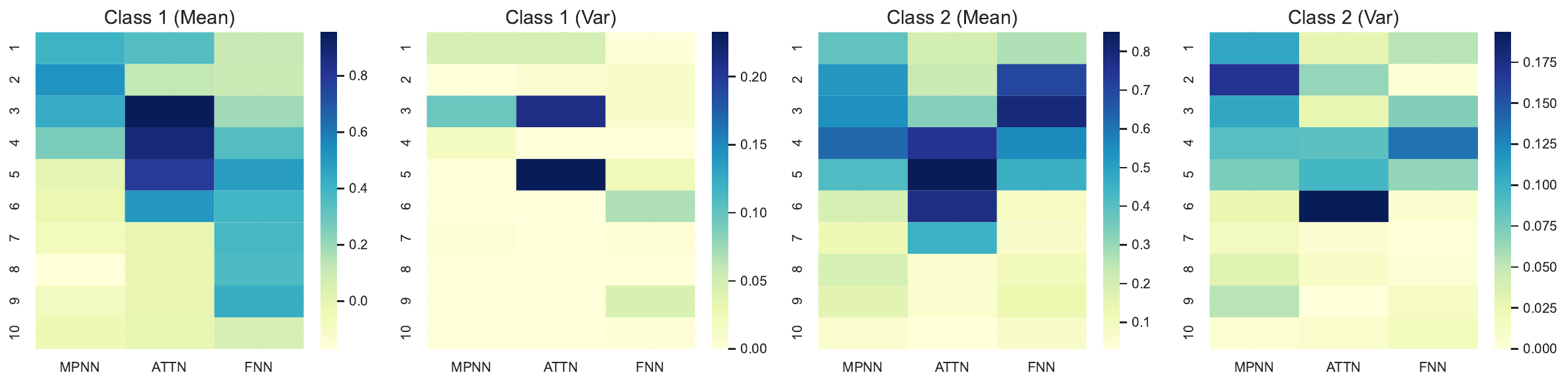}
    \caption{Class-wise mean and intra-class variance of recovery effects across modules and layers on the PROTEINS dataset, computed using the GPS Graph Transformer with the internal FNN removed from MPNN.}
    \label{fig:cma_pro_mpnn}
\end{figure*}
\subsection{Additional CMA Results}
\label{app:cma}
\subsubsection{CMA Variance Results on TRIANGLES}  The main text reports these class-wise averaged REs across modules and layers, revealing substantial inter-class variations in causal contributions. Here, we further present the variance of these REs within each class for TRIANGLES (Figure~\ref{fig:tri_var}), demonstrating that intra-class samples exhibit minimal local variance. This indicates that samples within the same class share highly consistent knowledge propagation pathways and causal mechanisms.

\subsubsection{CMA Results on PROTEINS} We additionally report both the mean and variance of recovery effects on the PROTEINS dataset (Figure~\ref{fig:cma_pro}). The results confirm a similar pattern of high inter-class divergence and low intra-class variance. However, a notable distinction emerges in the layer-wise behavior of attention modules: in PROTEINS, attention modules demonstrate high causal effects primarily in early layers, contrasting with the late-layer dominance observed in TRIANGLES. These results show that the functional roles of ATTN, FNN, and MPNN modules in Graph Transformers are highly specific to both datasets and classes, lacking a universal form. This stands in contrast to LLMs, where FNNs typically dominate in early-to-mid layers while ATTNs prevail in later layers.

\subsubsection{CMA Results without MPNN-internal FNN}

As discussed in the main text, the high discriminability and editing efficacy of the MPNN module are largely attributable to its internal FNN sub-module. To verify this hypothesis, we retrained the entire GPS Graph Transformer with the FNN component removed from within the MPNN module and subsequently performed CMA analysis. Table~\ref{tab:module_discriminability_mpnn} presents the average pairwise Pearson correlation of per-class layer-wise causal contribution profiles for this modified architecture. Compared to the full model reported in Table~\ref{tab:module_discriminability}, removing the internal FNN causes a substantial degradation in MPNN discriminability. This confirms that the class-specific causal patterns previously observed in MPNN are primarily driven by its internal FNN rather than the message-passing mechanism itself. We illustrate the CMA results on PROTEINS for this ablated model in Figure~\ref{fig:cma_pro_mpnn}. Compared to Figure~\ref{fig:cma_pro} where full model is used and MPNN contributions are distributed across all layers, removing the internal FNN causes MPNN's causal effects to concentrate in early-stage layers.

\begin{table}[t!]
\centering
\caption{Average pairwise Pearson correlation of per-class layer-wise causal contribution profiles across modules for the GPS Graph Transformer with the internal FNN removed from MPNN.}
\label{tab:module_discriminability_mpnn}
\begin{tabular}{cccc}
\toprule
Dataset & MPNN & ATTN & FFN \\
\midrule
TRIANGLES & 0.61 & 0.62 & 0.25 \\
PROTEINS & 0.70 & 0.67 & 0.30 \\
COIL & 0.64 & 0.58 & 0.31 \\
ENZYMES & 0.67 & 0.71 & 0.29 \\
\bottomrule
\end{tabular}
\end{table}

\subsection{Additional Editing Results}
\label{app:result}

\subsubsection{Additional Evaluation of Knowledge Preservation}

Beyond classification accuracy on the locality and test sets,
which reflects the preservation of predictive correctness,
we further assess changes in the model's predictive behavior
before and after editing using KL and JS divergences. As shown in Table~\ref{tab:prediction_preservation},
GraphKE substantially reduces both divergences on the
locality and test sets. On the test set, for example, GraphKE
reduces the KL divergence from 1.32 to 0.01 and the JS
divergence from 0.12 to 0.00, indicating that it better
preserves the original model's predictive behavior.

\begin{table}[t]
\centering
\caption{Prediction distribution divergence on PROTEINS under
batch editing with a batch size of 1. Lower values indicate
better preservation of the original predictive distributions.}
\label{tab:prediction_preservation}
\begin{tabular}{lcccc}
\toprule
& \multicolumn{2}{c}{Locality Set} & \multicolumn{2}{c}{Test Set} \\
\cmidrule(lr){2-3} \cmidrule(lr){4-5}
Method & KL $\downarrow$ & JS $\downarrow$ & KL $\downarrow$ & JS $\downarrow$ \\
\midrule
FT & 1.19 & 0.11 & 1.32 & 0.12 \\
GraphKE & 0.01 & 0.00 & 0.01 & 0.00 \\
\bottomrule
\end{tabular}
\end{table}

\begin{figure*}[htbp]
    \centering
    \includegraphics[width=0.95\textwidth]{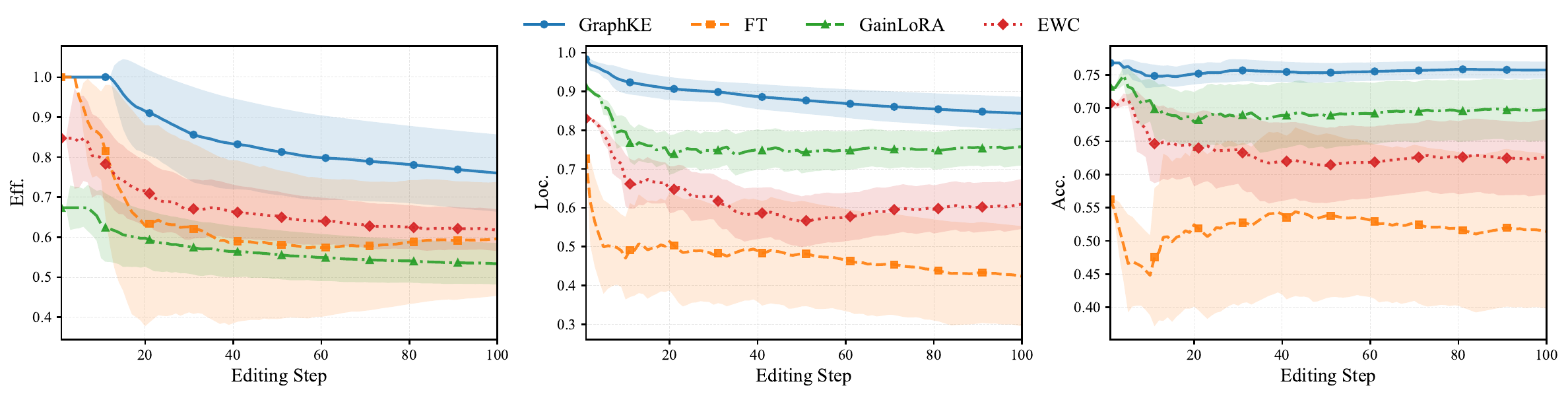}
    \caption{Full performance trajectory of sequential editing on the PROTEINS dataset from step 1 to 100.}
    \label{fig:proteins_seq_results}
\end{figure*}

\begin{figure*}[htbp]
    \centering
    \includegraphics[width=0.95\textwidth]{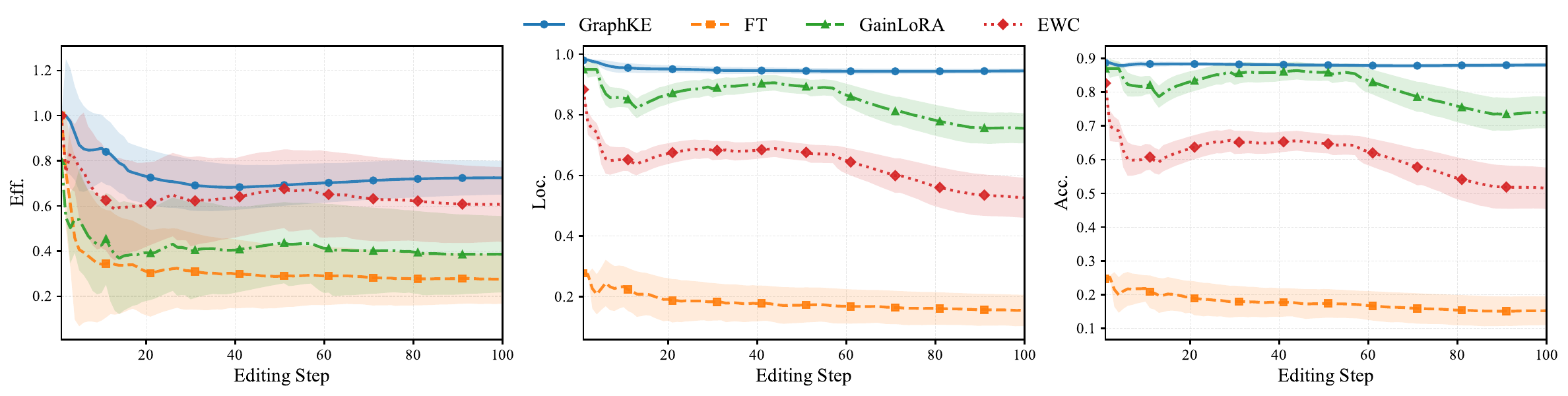}
    \caption{Full performance trajectory of sequential editing on the TRIANGLES dataset from step 1 to 100.}
    \label{fig:triangles_seq_results}
\end{figure*}
\subsubsection{Additional Sequential Editing Results}
Here, we provide the complete performance trajectories over the entire sequence of 100 editing steps on both PROTEINS and TRIANGLES datasets. These results supplement the summary statistics (average over first 10 steps and all 100 steps) reported in Table~\ref{tab:sequential_editing} of the main text.

Figure~\ref{fig:proteins_seq_results} illustrates the step-wise evolution of \textit{Eff.}, \textit{Loc.}, and \textit{Acc.} on the PROTEINS dataset, while Figure~\ref{fig:triangles_seq_results} presents the corresponding results on the TRIANGLES dataset. As observed, methods lacking explicit knowledge preservation mechanisms (e.g., FT) exhibit rapid degradation across all metrics within the initial 20 steps, suffering from catastrophic forgetting of both pretrained knowledge and previously edited knowledge. In stark contrast, GraphKE significantly enhances sequential editing performance through a simple yet effective mechanism: protecting the factual associations of the past edits $(K_m,V_m')$ ( Eq.~\ref{eq:seq_obj}), which effectively mitigates knowledge interference~\citep{liu2026betaedit}. Together, these full trajectories confirm that the advantages of GraphKE are not limited to early-stage editing but persist throughout extended sequential modifications, making it a reliable choice for practical deployment where models must accommodate continuous knowledge updates.

\begin{table*}[t]
\centering
\caption{Few-shot editing performance on GFMs under 3-shot and 5-shot settings.}
\label{tab:gfm_35}
\small
\begin{tabular}{lcccccc}
\toprule
& \multicolumn{6}{c}{PROTEINS}\\
\cmidrule(lr){2-7}
& \multicolumn{3}{c}{3-shot} & \multicolumn{3}{c}{5-shot} \\
\cmidrule(lr){2-4} \cmidrule(lr){5-7}
 & Eff. & Acc. & Z. Acc.& Eff. & Acc. & Z. Acc. \\
\midrule
Zere Shot & $100.0\pm{\footnotesize0.0}$ & $59.8\pm{\footnotesize5.2}$ & $23.7\pm{\footnotesize7.9}$ & $100.0\pm{\footnotesize0.0}$ & $59.8\pm{\footnotesize5.2}$ & $23.7\pm{\footnotesize7.9}$ \\
\midrule
FT & \best{$100.0\pm{\footnotesize0.0}$}  & $63.2\pm{\footnotesize6.5}$ &  $16.4\pm{\footnotesize5.6}$ & \best{$100.0\pm{\footnotesize0.0}$}  &$66.8\pm{\footnotesize6.0}$ &  $14.0\pm{\footnotesize5.1}$ \\
\addlinespace[2pt]
EWC & $85.4\pm{\footnotesize4.3}$ &  \second{$64.8\pm{\footnotesize6.8}$} & $20.4\pm{\footnotesize8.1}$ & $83.8\pm{\footnotesize5.5}$  & \second{$67.6\pm{\footnotesize8.5}$} &  $18.8\pm{\footnotesize7.4}$ \\
\addlinespace[2pt]
GainLoRA & $63.7\pm{\footnotesize8.4}$ & $62.6\pm{\footnotesize6.5}$ &  \second{$22.0\pm{\footnotesize7.3}$} & $57.6\pm{\footnotesize15.8}$  &$64.5\pm{\footnotesize5.4}$ &   \second{$20.6\pm{\footnotesize6.8}$} \\
\addlinespace[2pt]
GraphKE & \second{$94.5\pm{\footnotesize3.0}$} & \best{$69.4\pm{\footnotesize4.3}$} & \best{$23.2\pm{\footnotesize6.7}$} &\second{$87.2\pm{\footnotesize5.1}$}  &\best{$70.3\pm{\footnotesize5.0}$} &  \best{$22.1\pm{\footnotesize7.1}$} \\
\midrule
& \multicolumn{6}{c}{TRIANGLES}\\
\cmidrule(lr){2-7}
& \multicolumn{3}{c}{3-shot} & \multicolumn{3}{c}{5-shot} \\
\cmidrule(lr){2-4} \cmidrule(lr){5-7}
& Eff. & Acc. & Z. Acc.& Eff. & Acc. & Z. Acc.  \\
\midrule
Zere Shot & $100.0\pm{\footnotesize0.0}$ & $23.7\pm{\footnotesize7.9}$ & $59.8\pm{\footnotesize5.2}$ & $100.0\pm{\footnotesize0.0}$ & $23.7\pm{\footnotesize7.9}$ & $59.8\pm{\footnotesize5.2}$  \\
\midrule
FT & \best{$92.7\pm{\footnotesize6.2}$} & $30.8\pm{\footnotesize9.5}$ & $52.9\pm{\footnotesize4.5}$ & \best{$88.8\pm{\footnotesize9.7}$} & \second{$38.7\pm{\footnotesize9.5}$} & $51.2\pm{\footnotesize4.1}$ \\
\addlinespace[2pt]
EWC & \second{$84.4\pm{\footnotesize9.8}$} & \second{$32.7\pm{\footnotesize9.3}$} & $56.4\pm{\footnotesize6.7}$ & \second{$70.5\pm{\footnotesize7.5}$} & \best{$38.9\pm{\footnotesize8.7}$} & $54.1\pm{\footnotesize4.5}$ \\
\addlinespace[2pt]
GainLoRA & $42.7\pm{\footnotesize8.0}$ & $26.7\pm{\footnotesize7.6}$ & \second{$58.1\pm{\footnotesize5.6}$} & $34.7\pm{\footnotesize5.3}$ & $28.6\pm{\footnotesize7.2}$ & \second{$56.8\pm{\footnotesize2.6}$} \\
\addlinespace[2pt]
GraphKE & $80.6\pm{\footnotesize6.9}$ & \best{$33.2\pm{\footnotesize6.6}$} & \best{$58.8\pm{\footnotesize5.3}$} & $67.5\pm{\footnotesize6.8}$ & $36.5\pm{\footnotesize5.4}$ & \best{$58.1\pm{\footnotesize3.5}$} \\
\bottomrule
\end{tabular}%

\end{table*}
\subsubsection{Additional Editing Results on GFMs}
In the main text, we explore the application of GraphKE in graph foundation models (GFMs). Here, we first introduce the details of the TIG-based GFM pre-training. TIG is task-agnostic and extracts Transfer-Invariant Metadata (TIM) to ensure consistent semantic structures across heterogeneous graph datasets. Following the original TIG framework, we first apply Min-Max normalization to raw node features to obtain $\hat{X}$, then construct a bipartite graph $G^{(1)}$ between nodes and raw attributes with normalized edge weights $e^{(1)}_{ij} = \hat{x}_{ij} / \sum_j \hat{x}_{ij}$. Next, we build an attribute relationship graph $G^{(2)}$ via Node-Asp-Node paths and apply SVD to obtain a fixed-dimensional TIM embedding $F^{(2)}$. The final unified TIM node embedding is computed as $F^{(3)} = A^{(1)} F^{(2)} W_\phi$, where $W_\phi$ is a learnable matrix. 

The model is then trained with the following self-supervised contrastive objective:
\begin{equation}
    \begin{split}
        \mathcal{L}(v_i) = &-\|\text{Norm}(z_i) - \text{Mean}(\text{Norm}(Z))\|^2 \\
        &+ \frac{1}{|\mathcal{N}(v_i)|} \sum_{v_j \in \mathcal{N}(v_i)} \|z_i - z_j\|^2,
    \end{split}
\end{equation}
where $Z = f_\theta(A, F^{(3)})$ is the output of the Graph Transformer. This objective learns generalizable graph patterns without downstream labels, providing a robust foundation for subsequent few-shot adaptation.

Beyond the few-shot editing performance under the 1-shot setting in the main text. Here, we additionally present the results for 3-shot and 5-shot settings. As shown in Table~\ref{tab:gfm_35}, our method consistently outperforms all baselines in both scenarios. We observe that as the shot increases, fine-tuning exhibits improved generalization with reduced overfitting to the edit set, thereby achieving better test-set performance and narrowing the gap with our approach. This limitation has been discussed in Section~\ref{sec:conclusion}: in large-scale batch editing scenarios, the effectiveness of our method is compromised by intrinsic knowledge conflicts inherent to the field of knowledge editing. Nevertheless, our method demonstrates superior preservation of pre-trained knowledge compared to fine-tuning approaches, effectively retaining zero-shot prediction capabilities in unrelated domains.
\begin{table*}[htbp]
\centering
\caption{Hyperparameter settings of GraphKE across eight datasets.}
\label{tab:hyper}
% \resizebox{\linewidth}{!}{%
\begin{tabular}{lcccccccc}
\toprule
\textbf{Setting}
& \textbf{PROTEINS}
& \textbf{TRIANGLES}
& \textbf{COIL}
& \textbf{ENZYMES}
& \textbf{Cora}
& \textbf{CiteSeer}
& \textbf{Enron}
& \textbf{SocialEvo} \\
\midrule
\#Layers
& 2 & 2 & 2 & 2 & 2 & 2 & 2 & 2 \\
Layer Strategy
& Causal & Causal & Causal & Causal & Causal & Causal & Causal & Causal \\
Module Strategy
& FNN & FNN & FNN & FNN & FNN & FNN & FNN & FNN \\
Node Strategy
& All & All & All & All & -- & -- & -- & -- \\
Regularization Strength
& 500 & 300 & 300 & 500 & 500 & 500 & 500 & 500 \\
\bottomrule
\end{tabular}%
% }
\end{table*}

\subsection{Additional Ablation Study}
\label{app:ablation}

We first summarize the key hyperparameter settings of GraphKE
in Table~\ref{tab:hyper}, including the number of edited layers
(\#Layers), the layer selection strategy (causal mediation
analysis or fixed-layer selection; see Fig.~\ref{fig:module_layer_ke}),
the module selection strategy (ATTN, FNN, or MPNN), the node selection strategy (All, Small,
Medium, Large, or Random), and the regularization strength,
which controls the preservation of pre-trained knowledge.
For node classification and link prediction, the node selection
strategy is not applicable, as we directly optimize the
representation of the target node or target node pair,
respectively (see Appendix~\ref{app:node_link_editing}).

In the main text, we have investigated the impact of the edited module and the GNN backbone architecture on editing performance. Here, we further analyze three additional factors: the number of edited layers, the regularization coefficient for pretrained knowledge preservation, and the node selection strategy. Unless otherwise specified, all experiments are conducted on the TRIANGLES dataset under the batch editing setting with a batch size of 1, reporting the edit efficacy (\textit{Eff.}) and edit locality (\textit{Loc.}).

\subsubsection{Impact of Number of Edited Layers}
\begin{figure}[t!]
    \centering
    \includegraphics[width=0.45\textwidth]{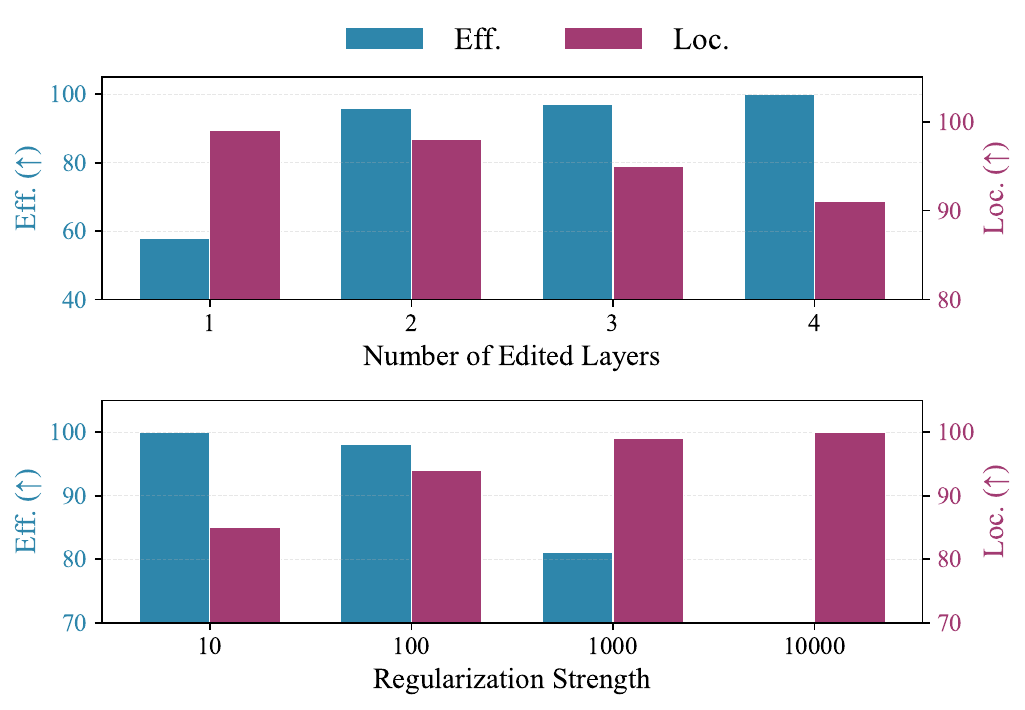}
    \caption{Ablation study on the number of edited layers (\textbf{upper}) and regularization strength (\textbf{lower}) on the TRIANGLES dataset.}
    \label{fig:hyper}
\end{figure}

By default, GraphKE selects the top-2 layers with the highest causal contribution for editing. To understand the sensitivity to this choice, we evaluate editing 1, 2, 3, and 4 layers. As shown in Figure~\ref{fig:hyper} (upper), editing only a single layer yields merely $\sim$50\% \textit{Eff.}, indicating insufficient capacity to accommodate new knowledge \citep{mengmass}. In contrast, editing 2, 3, or 4 layers consistently achieves over 96\% \textit{Eff.}. However, we observe a slight trade-off: as the number of edited layers increases, \textit{Loc.} exhibits a marginal decline, though it remains above 90\% in all cases. This suggests that editing 2 layers strikes an optimal balance between efficacy and locality.
\subsubsection{Impact of Regularization Strength}
The default regularization coefficient is set to 300 for TRIANGLES dataset. We examine its sensitivity by varying the value among $\{10, 100, 1000, 10000\}$. Figure~\ref{fig:hyper} (lower) reveals a clear trade-off: increasing the regularization strength improves \textit{Loc.} but at the cost of reduced \textit{Eff.}. At the extreme value of 10000, \textit{Loc.} reaches 100\% while \textit{Eff.} drops to 0\%, indicating excessive constraint that prevents any meaningful update. For the remaining values (10, 100, 1000), both metrics stay above 80\%, and notably, around 100, both \textit{Eff.} and \textit{Loc.} exceed 90\%. This demonstrates that GraphKE is robust to hyperparameter choices and allows for flexible tuning across a wide range without significant performance degradation.

\subsubsection{Impact of Edited Nodes}
\begin{figure}[t!]
    \centering
    \includegraphics[width=0.45\textwidth]{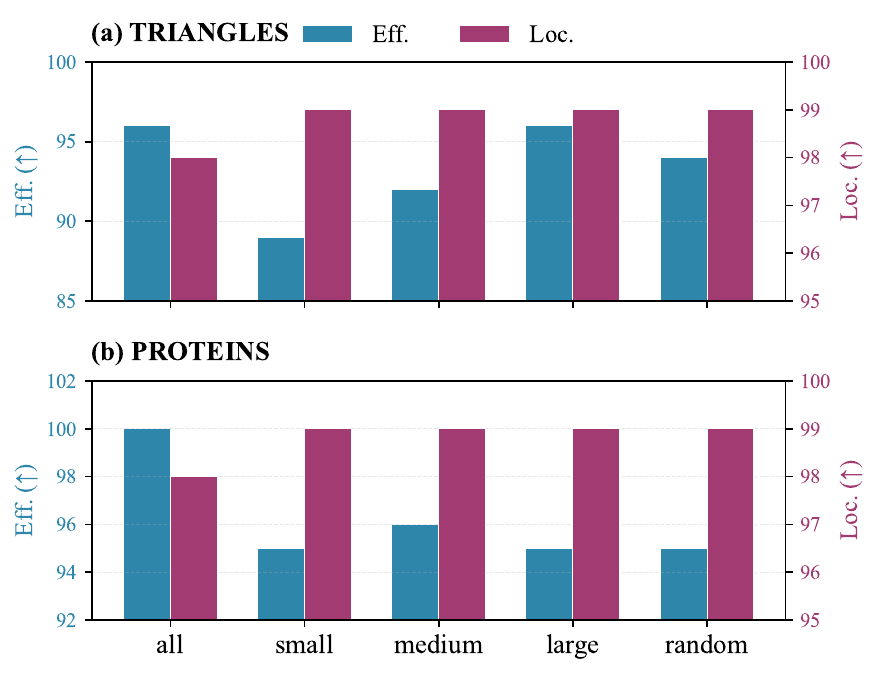}
    \caption{Impact of edited node selection strategy on TRIANGLES (\textbf{upper}) and PROTEINS (\textbf{lower}).}
    \label{fig:ablation_nodes}
\end{figure}

By default, GraphKE intervenes on the representations of all nodes. Here, we investigate whether selectively editing nodes grouped by degree—Small, Medium, and Large, following the grouping strategy in Section~\ref{subsec:cma}—can improve performance. Results on TRIANGLES and PROTEINS are presented in Figure~\ref{fig:ablation_nodes} (upper) and (lower), respectively. For reference, we include baselines of editing all nodes and editing a randomly selected one-third of nodes. On TRIANGLES, editing only Large-degree nodes achieves higher \textit{Loc.} due to the reduced intervention scope, while maintaining the edit efficacy. On the PROTEINS dataset, however, editing specific node groups offers no clear advantage over editing all nodes. While it better preserves locality, this comes at the cost of significantly reduced \textit{Eff.}. These results justify our default choice of intervening on all nodes to ensure reliable editing efficacy across diverse graph domain.

\section{GraphKE on Node Classification and Link Prediction}
\label{app:node_link_editing}

In the main text, we present GraphKE in the graph classification
setting. Here, we extend it to node
classification and link prediction.
\subsection{Node Classification}

Given a graph $\mathcal{G}=(\mathcal{V},\mathcal{E},\mathbf{X})$
and a target node $v\in\mathcal{V}$, we construct its $h$-hop
neighborhood subgraph $\mathcal{G}_v^h$:
\begin{equation}
\mathcal{V}_v^h
=
\{u\in\mathcal{V}\mid d_{\mathcal{G}}(u,v)\leq h\},
\qquad
\mathcal{G}_v^h
=
\mathcal{G}[\mathcal{V}_v^h],
\end{equation}
where $d_{\mathcal{G}}(u,v)$ denotes the shortest-path distance
between nodes $u$ and $v$, and $\mathcal{G}[\mathcal{V}_v^h]$
denotes the subgraph induced by $\mathcal{V}_v^h$.
Under the node classification setting, we define a knowledge
edit as $(\mathcal{G}_v^h,v,y_v^{\mathrm{old}},y_v^{\mathrm{new}})$,
specifying the desired change from the original prediction
$y_v^{\mathrm{old}}$ to the target label $y_v^{\mathrm{new}}$.

To perform the edit, we first apply causal mediation analysis,
as in the graph classification setting, to identify the critical
layers. We then feed $\mathcal{G}_v^h$ into the Graph Transformer
and optimize the representation of the target node $v$ using
the objective in Equation~\ref{eq:node_loss}. Unlike graph
classification, which optimizes the representations of all nodes
in the input graph, node classification only optimizes the
representation of the target node. Finally, we obtain the
corresponding weight update using either the batch or sequential
editing solution in Equation~\ref{eq:batch_solution} or
Equation~\ref{eq:seq_solution}, respectively.

\subsection{Link Prediction}

Given a target node pair $(u,v)$, we construct its $h$-hop
enclosing subgraph $\mathcal{G}_{u,v}^h$, which captures the
local structural context surrounding both target nodes:
\begin{equation}
\begin{aligned}
\mathcal{V}_{u,v}^h
&=
\{w\in\mathcal{V}\mid
d_{\mathcal{G}}(w,u)\leq h
\ \text{or}\
d_{\mathcal{G}}(w,v)\leq h\},\\
\mathcal{G}_{u,v}^h
&=
\mathcal{G}[\mathcal{V}_{u,v}^h].
\end{aligned}
\end{equation}
Similarly, we define a knowledge edit for the link prediction task as
$(\mathcal{G}_{u,v}^h,u,v,y_{uv}^{\mathrm{old}},
y_{uv}^{\mathrm{new}})$, specifying the desired change in
the prediction for the target node pair $(u,v)$.

The editing procedure follows that of node classification.
The key difference is that we jointly optimize the
representations of both target nodes $u$ and $v$, rather
than that of a single target node. The remaining steps,
including causal localization and weight updates using
Equation~\ref{eq:batch_solution} or
Equation~\ref{eq:seq_solution}, remain unchanged.

\end{document}